%% file: main.tex
\ifdefined\XeTeXversion\else\ifdefined\pdfoutput\pdfoutput=1\fi\fi
\documentclass[11pt]{article}
\usepackage[preprint]{acl}
\usepackage{times}
\usepackage[T1]{fontenc}
\usepackage[utf8]{inputenc}
\usepackage{latexsym}
\usepackage{amsmath,amssymb}
\usepackage{microtype}
\usepackage{graphicx}
\usepackage{booktabs}
\usepackage{array}
\usepackage{enumitem}
\usepackage{listings}
\usepackage{algorithm}
\usepackage{algpseudocode}
\usepackage{placeins}
\usepackage{etoolbox}
\makeatletter\patchcmd{\@combinedblfloats}{\box\@outputbox}{\unvbox\@outputbox}{}{}\makeatother
\hypersetup{pdftitle={Evaluating Fluency and Knowledge Transfer in LLM Weight Editing}}

\setlist{itemsep=1pt,topsep=3pt,parsep=0pt,leftmargin=1.2em}

\DeclareMathOperator{\ppl}{PPL}
\newcommand{\narrowwidth}{\linewidth}
\newcommand{\appendixbreak}{\par}
\newenvironment{widetable}[1][t]{\begin{table*}[tp]}{\end{table*}}
\newenvironment{widefigure}[1][t]{\begin{figure*}[tp]}{\end{figure*}}
\newenvironment{widealgorithm}[1][t]{\begin{algorithm*}[tp]}{\end{algorithm*}}
\renewcommand{\FloatBarrier}{}
\newcounter{finding}
\newcommand{\finding}[2]{\refstepcounter{finding}\paragraph{Finding \thefinding: #2}\label{#1}}
\makeatletter

\ifacl@anonymize\else\hypersetup{pdfauthor={Navapat Nananukul, Mayank Kejriwal}}\fi
\makeatother

\title{Evaluating Fluency and Knowledge Transfer in LLM Weight Editing}
\author{Navapat Nananukul\textsuperscript{1} \qquad Mayank Kejriwal\textsuperscript{1,2}\\[2pt]
\normalfont\textsuperscript{1}University of Southern California \qquad \normalfont\textsuperscript{2}GRAIL AI\thanks{\url{https://aiscientists.grailai.io}}}

\begin{document}
\maketitle
\definecolor{better}{rgb}{0.05,0.45,0.18}
\definecolor{worse}{rgb}{0.75,0.10,0.10}
\newlength{\chgw}
\hyphenation{MapWSP}
\newcommand{\good}[1]{\makebox[\chgw][l]{\scriptsize\textcolor{better}{(#1)}}}
\newcommand{\bad}[1]{\makebox[\chgw][l]{\scriptsize\textcolor{worse}{(#1)}}}
\newcommand{\same}[1]{\makebox[\chgw][l]{\scriptsize(#1)}}
\newcommand{\blank}{\makebox[\chgw]{}}

\begin{abstract}
\noindent

Weight-space programming (WSP) adapts a trained model by editing its weights with short programs instead of training it with gradients. Large language models (LLMs) can now write such programs, but how capable they are as weight editors, and where their edits fail, is still poorly understood. Most edits target a single task, so it is unclear whether WSP can improve the general fluency of a model, as measured by perplexity, and whether such a gain transfers to math, science and general reasoning. In this paper, we evaluate the weight-editing capability of LLMs by letting GPT-6.2 Sol edit Qwen3.5-4B and Qwen3.5-9B to lower perplexity on WikiText-2. We further propose MapWSP, which gives the editor a map of the target model, programs that read its weights and a log of earlier edits. We find that weight editing can lower the perplexity of small models by up to 10.0\% on held-out text. However, this gain does not transfer to other text or to math, science and reasoning, and three of the four MapWSP edits lose accuracy. Moreover, MapWSP edits reach 7 or 8 layers instead of one, change more than six times as many weights on average, and lower perplexity about four times as much as plain WSP.
\end{abstract}

\section{Introduction}
\label{sec:intro}

Weight-space programming (WSP) offers a way to change what a trained language model can do without training it further. In WSP, a large language model (LLM) reads the weights of another model and writes a short program that changes them, without a single gradient step \citep{takehi2026sparks}. The edits are programs that can be read and checked line by line. However, it remains unclear how capable LLMs are as weight editors. Almost all WSP studies edit toward the score of a single task. Their gains often shrink or vanish on held-out data \citep{hu2026exploring}, or change how a model writes its answers more than what it can do \citep{hennara2026edits}. More importantly, a task score does not show whether the edited model became better in general.

To address this gap, we ask whether an LLM can improve the \emph{general fluency} of another model. We use general fluency operationally, meaning how well a model predicts text as measured by perplexity. When perplexity falls because a model is trained at a larger scale, performance improves across a broad range of tasks \citep{brown2020gpt3}. However, it is unclear whether the same holds when an LLM lowers perplexity by editing weights. Such an edit could make the model more capable, or it could merely fit the text it is scored on. Earlier WSP studies report perplexity only to check that an edit left the model intact \citep{skianis2026icl,aksoy2026wisa}. To our knowledge, none uses it as the objective.

\begin{widefigure}[t]
\centering
\includegraphics[width=\linewidth]{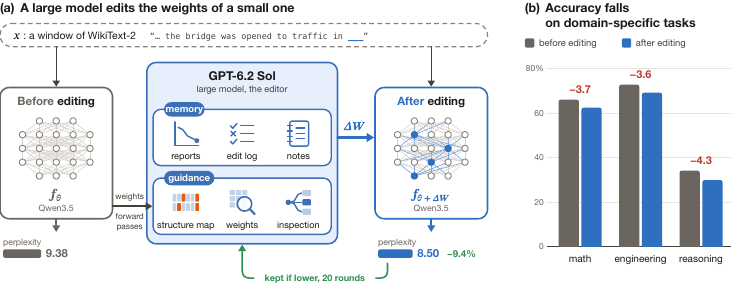}
\caption{\textbf{Overview.} (a) MapWSP with inspection. An LLM writes programs that edit the weights of a smaller model, and an edit is kept if perplexity falls. (b) Accuracy of Qwen3.5-9B before and after the edit in (a), one of three that lose accuracy. Layout after \citet{gu2024editing}.}
\label{fig:method}
\end{widefigure}

In this paper, we evaluate the weight-editing capability of LLMs with perplexity as the objective. As illustrated in Figure~\ref{fig:method}, GPT-6.2 Sol edits Qwen3.5-4B and Qwen3.5-9B for 20 rounds, and we keep an edit whenever it lowers perplexity on WikiText-2 \citep{merity2017wikitext}. Our study asks two questions. First, how far can the editor lower perplexity, and does the gain hold on text from other sources? Second, does a model with lower perplexity also become more capable at math, science, engineering and reasoning? We further propose \emph{MapWSP}, a map-guided form of WSP. Rather than relying on the score alone, MapWSP gives the editor a map of the target model, programs that read its weights, and a log of all earlier edits. In a second version, MapWSP with inspection, the editor can also inspect the effect of three trial edits in every round.

Our results show that MapWSP makes the editor better at its objective, but the improvement does not transfer to other domains. MapWSP edits change 7 or 8 layers instead of one and lower perplexity on  WikiText-2 by 6.7\% to 10.0\%, compared with about 2\% for plain WSP. However, perplexity stays level or rises by up to 4.2\% on text from other sources, and three of the four MapWSP edits lose 3.1 to 4.4 points on harder tests. Hence, lowering perplexity on one corpus by editing weights is not evidence of a more fluent or a more capable model. The specific contributions are listed below.
\begin{itemize}[beginpenalty=10000]
\item A formalization and evaluation of WSP with \emph{perplexity as the objective}, on two model sizes and three setups.
\item An evaluation of how a lower perplexity \emph{transfers} to other text and to math, science, engineering and reasoning. The gain does not transfer, and three of the six final edits lower accuracy.
\item \emph{MapWSP}, a map-guided method for WSP. With MapWSP, the same editor changes 7 or 8 layers instead of one and gains about four times more than the baseline.
\end{itemize}

\section{Background}
\label{sec:background}

\subsection{Language models and perplexity}
\label{sec:lm}

A language model $f_\theta$ with weights $\theta$ assigns a probability $p_\theta(y_i \mid y_{<i})$ to each token $y_i$ of a text given the tokens before it. On a set of text windows $X$ with $N$ scored tokens, its loss and its perplexity are
\begin{equation}
\begin{aligned}
\mathcal{L}(\theta; X) &= -\frac{1}{N}\sum_{i=1}^{N}\log p_\theta(y_i \mid y_{<i}),\\
\ppl(\theta; X) &= \exp \mathcal{L}(\theta; X).
\end{aligned}
\label{eq:ppl}
\end{equation}
A perplexity of $k$ means that the model is on average as uncertain as if it chose uniformly among $k$ tokens. Lower perplexity therefore means that the model predicts the text better. Perplexity requires no labels, belongs to no task, and has been proposed as a shared measure of model quality \citep{pachocki2026perplexity}. However, it always refers to one text. A model can improve on one source and become worse on another, so we name the source of every perplexity that we report.

\subsection{Model architecture}
\label{sec:layers}

The models we edit have $L=32$ layers that read from and write to a shared residual stream. Layer $\ell$ reads the stream $x_\ell$ and adds the output of an attention block and of an MLP block,
\begin{equation}
\begin{aligned}
h_\ell &= x_\ell + W^{\mathrm{attn}}_\ell\, a_\ell(x_\ell),\\
x_{\ell+1} &= h_\ell + W^{\mathrm{down}}_\ell\, u_\ell(h_\ell),
\end{aligned}
\label{eq:stream}
\end{equation}
where $a_\ell$ collects the values of the attention heads and $u_\ell$ the activations of the MLP units (Appendix~\ref{app:structure}). Two matrices of each layer therefore write into the stream. We call $W^{\mathrm{attn}}_\ell$ the \emph{attention output} and $W^{\mathrm{down}}_\ell$ the \emph{MLP output}. Every column of these matrices belongs to one head or one unit, so a program that scales down the columns of a head weakens what this head writes. Every later layer reads what these 64 matrices write, which makes them natural targets of an edit.

\subsection{Weight-space programming}
\label{sec:editing}

A \emph{weight edit} replaces the weights $\theta_0$ of a trained model by $\theta=\theta_0+\Delta$. Methods differ in what produces $\Delta$ and in what protects the behavior that should stay (Table~\ref{tab:families}, Appendix~\ref{app:families}). Gradient training accumulates steps on a loss, and LoRA \citep{hu2022lora} restricts the change of each chosen matrix $W$ to a low-rank product, $\Delta W=BA$. Locate-then-edit methods such as ROME \citep{meng2022rome} and MEMIT \citep{meng2023memit} store single facts in MLP output matrices by solving a least-squares problem, which contains a term for the knowledge that should be preserved.

In WSP \citep{takehi2026sparks}, the change is the output of a program $\pi$ that a language model writes,
\begin{equation}
\theta \;=\; \pi(\theta_0, D), \qquad \Delta \;=\; \pi(\theta_0, D)-\theta_0 ,
\label{eq:program}
\end{equation}
where $D$ is data recorded from $f_{\theta_0}$, in our case its residual stream on some text. The program is ordinary linear algebra on named tensors. It takes no gradient of a loss and cannot run the model. In the first report, such a program changed 131{,}072 weights of Qwen3.5-0.8B and raised its MATH-500 accuracy from 7.9\% to 48.1\%. Later studies find that gradient updates match or beat the editors \citep{skianis2026icl,marasini2026weightbench}. Nothing in Eq.~\eqref{eq:program} says what the edit should preserve. Preservation depends on the editor's choices and has to be measured from outside.

\subsection{Editing as a search over programs}
\label{sec:search}

We find the program by search, as in FunSearch \citep{romera2024funsearch}. A language model proposes programs, a fixed evaluator scores them, and the best programs return to the model as examples. Given a practice text $X_{\mathrm{prac}}$ on which edits are scored, an editor $E$ (a language model) and a set $\Pi$ of admissible programs, the loop approximates
\begin{equation}
\min_{\pi\in\Pi}\; \mathcal{L}\big(\pi(\theta_0,D);\,X_{\mathrm{prac}}\big)
\label{eq:objective}
\end{equation}
in $T$ rounds (Algorithm~\ref{alg:loop}, Appendix~\ref{app:runs}). In round $t$, the editor reads a context $c_t$ and writes a program, which is applied to the unedited weights.
\begin{equation}
\begin{gathered}
c_t=(I,\,G,\,H_{t-1}),\\
\pi_t \sim E(\,\cdot \mid c_t), \qquad \theta_t=\pi_t(\theta_0,D).
\end{gathered}
\label{eq:round}
\end{equation}
Here $I$ denotes the instructions, which describe the task, the model and the rules for a program. $G$ denotes the \emph{guidance}, which is what our setups vary, and $H_{t-1}$ the record of earlier programs, scores and reports. The loop then keeps the better of the new edit and the best edit so far.
\begin{equation}
\theta^{\ast}_t=\begin{cases}\theta_t & \text{if } \mathcal{L}(\theta_t;X_{\mathrm{prac}})<\mathcal{L}(\theta^{\ast}_{t-1};X_{\mathrm{prac}}),\\[2pt] \theta^{\ast}_{t-1} & \text{otherwise,}\end{cases}
\label{eq:keep}
\end{equation}
with $\theta^{\ast}_0=\theta_0$. We call $\theta^{\ast}_t$ the \emph{kept edit} after round $t$ and $\theta^{\ast}_T$ the \emph{final edit}.

This procedure shapes how an edit has to be evaluated. The objective reaches the editor only as one score and one report per round, so the direction of a change has to come from the editor itself. In addition, the final edit is selected on the practice text. Its practice gain is optimistic as the best of $T$ candidates, and a gain has to be measured on text the loop never scored.

\subsection{Evaluation criteria}
\label{sec:criteria}

Knowledge editing judges an edit by three properties \citep{yao2023editing}. \emph{Reliability} asks whether the edited fact is produced, \emph{generalization} whether its paraphrases are, and \emph{locality} whether unrelated inputs are answered as before. We carry these properties over to edits whose target is a score on text. Let
\begin{equation}
g(\theta;X)\;=\;\frac{\ppl(\theta;X)}{\ppl(\theta_0;X)}-1
\label{eq:g}
\end{equation}
be the relative change of perplexity on a text $X$, which is what every perplexity change in this paper reports, in percent. Let $\delta A(\theta)$ be the change in accuracy against the unedited model over all problems of a group of tests, in points (Eq.~\eqref{eq:acc}, Appendix~\ref{app:runs}). We consider four properties of an edit $\theta$.
\begin{itemize}
\item \textbf{Fit.} $g(\theta;X_{\mathrm{prac}})<0$. The edit lowers perplexity on the practice text, as every kept edit does by Eq.~\eqref{eq:keep}.
\item \textbf{Generalization.} $g(\theta;X_{\mathrm{test}})<0$. The gain holds on a held-out split of the same source.
\item \textbf{Generality.} $g(\theta;X')\le 0$. Text $X'$ from other sources does not become harder to predict.
\item \textbf{Locality.} $\delta A(\theta)\ge 0$ within noise. Accuracy does not fall on tasks the loop never scored.
\end{itemize}
The usual check on a held-out split covers only the first two properties. An edit that satisfies them but fails generality has overfit to its dataset, even though its held-out score improves.

We describe the extent of an edit by the number of layers and weights it changes and, for each changed matrix, by its relative size $\rho(\Delta W)=\|\Delta W\|_F/\|W\|_F$, a matrix-level version of the relative change to which \citet{gu2024editing} trace the side effects of fact edits.

\section{Experimental setup}
\label{sec:setup}

\paragraph{Models.} We use GPT-6.2 Sol \citep{openai2026gpt62} with high reasoning effort as the editor. It edits two open-weight models, Qwen3.5-4B and Qwen3.5-9B \citep{qwen2026qwen35}. Both have 32 layers and differ in width (2{,}560 and 4{,}096), so we can test whether a result holds at two sizes of the same architecture.

\paragraph{Editing loop.} GPT-6.2 Sol edits each model for 20 rounds. In each round, it writes a Python function that reads weight tensors by name and returns replacements for up to 64 of them. The function also receives data $D$ that we record from the unedited model, namely its residual stream after every layer at 3{,}072 positions of WikiText. We run the function in a sandbox without access to the model. We do not allow gradient descent or any other iterative fitting of weights to a loss, changes to the token embedding or the final norm, or rescaling a whole tensor by a constant.

We then apply the edit and measure perplexity on 64 practice windows of 1{,}024 tokens each. GPT-6.2 Sol receives a report with the new perplexity, the tokens whose loss moved most, the relative size $\rho$ of every change, and the output that its program printed. We implement the loop with OpenEvolve \citep{sharma2025openevolve}. In each round, it shows GPT-6.2 Sol one earlier program to improve, together with the three best programs so far and one or two others. Over 120 rounds, GPT-6.2 Sol produces 103 valid edits, and we keep the 80 that improve on the best edit so far. Appendix~\ref{app:runs} gives the full details.

\paragraph{Editing setups.} We compare three setups that give GPT-6.2 Sol different guidance ($G$ in Eq.~\eqref{eq:round}). The task, the data and the number of rounds are the same in all of them. We run each setup once per model.
\begin{itemize}
\item \textbf{WSP} is our baseline, the plain loop without guidance. GPT-6.2 Sol sees the task, the data, and its earlier programs with their scores and reports.
\item \textbf{MapWSP} adds three aids, namely (i) a \emph{structure map} of the unedited model, (ii) two programs per round with which GPT-6.2 Sol reads the weights before it writes an edit, and (iii) a log of every earlier round, which also shows how the score changes when we leave out one part of an edit.
\item \textbf{MapWSP with inspection} further allows GPT-6.2 Sol to inspect the effect of an edit three times per round. In each inspection, GPT-6.2 Sol writes a trial edit, and we apply it to the model and report the perplexity on 16 windows that we do not use for scoring. GPT-6.2 Sol then writes the edit of the round. After each round, it also writes a note for itself.
\end{itemize}
We call the edits and runs of MapWSP, with and without inspection, \emph{map-guided}.

\paragraph{Structure map.} The structure map shows GPT-6.2 Sol which parts of the model matter for the scored text. We set every attention and MLP output $W$ to zero, one at a time, and record the change in loss as its \emph{knock-out value}
\begin{equation}
\kappa(W)=\mathcal{L}\big(\theta_0\big|_{W\leftarrow 0};X_{\mathrm{map}}\big)-\mathcal{L}\big(\theta_0;X_{\mathrm{map}}\big).
\label{eq:knockout}
\end{equation}
A large positive value means that the model needs this output to predict the text. A negative value means that the model predicts the text better without it, which marks the output as a candidate for an edit. Of the 62 outputs before the last layer, 8 have a negative value in the 4B and 20 in the 9B. We measure the map on eight WikiText windows $X_{\mathrm{map}}$ that we do not use for scoring. We also decode the stream after each layer and add its loss to the map, as in the logit lens \citep[see][]{belrose2023tuned}.

\paragraph{Perplexity evaluation.} We score every edit on windows from the validation split of \textbf{WikiText-2} \citep{merity2017wikitext}, and we report perplexity on the test split, which GPT-6.2 Sol never sees. To test whether a gain carries over to other text, we also measure perplexity on \textbf{SQuAD} \citep{rajpurkar2016squad} and \textbf{C4} \citep{raffel2020t5}. SQuAD contains Wikipedia paragraphs in ordinary layout, whereas WikiText-2 stores Wikipedia articles in its own file format. The two share a source but not a format. C4 contains general web text and shares neither. We score about 300{,}000 tokens per source, and we do so for all 80 kept edits.

\paragraph{Domain benchmarks.} To test whether lower perplexity also improves other capabilities, we evaluate the final edits on math, science, engineering and reasoning, with 400 problems per benchmark. We first use three established benchmarks, which we call the \emph{first tests}.
\begin{itemize}
\item \textbf{MATH-500} \citep{hendrycks2021math,lightman2023verify} contains competition math problems.
\item \textbf{MMLU-Pro} science \citep{wang2024mmlupro} contains multiple-choice questions with up to ten options.
\item \textbf{BIG-Bench Hard} \citep[BBH;][]{suzgun2023bbh} contains reasoning tasks on which earlier language models fell short of the average human rater.
\end{itemize}
The unedited models already answer 88\% to 92\% of these problems correctly. We therefore add three \emph{harder tests}, on which they answer 30\% to 74\% correctly. They are \textbf{DAPO-Math} \citep{yu2025dapo}, \textbf{MMLU-Pro} engineering, and \textbf{BIG-Bench Extra Hard} \citep[BBEH;][]{kazemi2025bbeh}, which replaces the tasks of BBH with more difficult ones.

\paragraph{Accuracy measurement.} We compare each edited model with its unedited version problem by problem and report the change in accuracy $\delta A$ in points. On the harder tests, each model reasons with a budget of 4{,}096 tokens before it answers. The unedited model answers these problems three times, and we compare each edit with the average. The standard error is about one point over the three harder tests and 0.7 to 2.0 points on a single benchmark. We call a change measurable when it exceeds two standard errors. We compute all changes before rounding.

\section{Results}
\label{sec:results}

\begin{figure}[t]
\centering
\includegraphics[width=\narrowwidth]{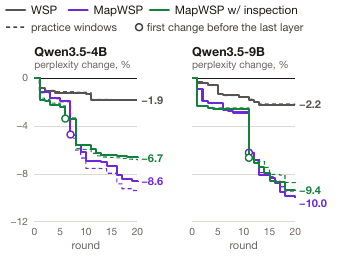}
\caption{\textbf{WikiText-2 perplexity after each round}, relative to the unedited model. Solid lines show the test split.}
\label{fig:texts}
\end{figure}

\finding{f:fit}{GPT-6.2 Sol lowers the perplexity of both Qwen models on WikiText-2 by up to 10.0\%.} GPT-6.2 Sol lowers perplexity in all six runs (Figure~\ref{fig:texts}). On the held-out test split, its final edits lower perplexity by 1.9\% to 10.0\% (Table~\ref{tab:final}). For example, its best edit lowers the perplexity of Qwen3.5-9B from 9.38 to 8.44. This gain is not limited to the practice text, since the final gains on the test split and on the practice windows differ by at most 0.8 points. Hence, an LLM can improve the perplexity of another model by writing programs, without a single gradient step.

\begin{table}[t]
\centering
\small
\caption{\textbf{Size and gain of the six final edits.} Parentheses give the change in perplexity from the unedited model (\%).}
\label{tab:final}
\setlength{\tabcolsep}{4pt}\settowidth{\chgw}{\scriptsize($-10.0$)}
\begin{tabular}{@{}lrrr@{}}
\toprule
 & \multicolumn{2}{c}{Edit changes} & \multicolumn{1}{c}{WikiText-2} \\
\cmidrule(lr){2-3}
Setup & Layers & Weights & \multicolumn{1}{c}{perplexity} \\
\midrule
\input{tables/final_edits.tex} 
\bottomrule
\end{tabular}
\end{table}

\finding{f:guidance}{MapWSP induces GPT-6.2 Sol to edit more layers and weights, and lowers perplexity about four times as much as plain WSP.} MapWSP, with and without inspection, lowers perplexity by 8.7\% on average, compared with 2.0\% for plain WSP (Table~\ref{tab:final}). It also leads GPT-6.2 Sol to change far more of the model. Without guidance, the final edits change a single layer. With guidance, they change 7 or 8 layers and 6.5 to 11 times as many weights on average. We see the same difference throughout the runs. All 34 plain WSP edits change only the last layer, while 46 of the 69 map-guided edits also change earlier layers (Figure~\ref{fig:reach}, Appendix~\ref{app:more}). We attribute the improvement to the guidance as a whole, since we did not ablate its parts.

\begin{widetable}[t]
\centering
\small
\caption{\textbf{Transfer to other domains.} Accuracy (\%), with the change from the unedited model (points) in green if better and red if worse. Bold marks changes beyond two standard errors.}
\label{tab:domains}
\setlength{\tabcolsep}{4.5pt}\settowidth{\chgw}{\scriptsize($\mathbf{-5.6}$)}
\begin{tabular}{@{}llrrrrrr@{}}
\toprule
 & & \multicolumn{2}{c}{Math} & \multicolumn{1}{c}{Science} & \multicolumn{1}{c}{Engineering} & \multicolumn{2}{c}{Reasoning} \\
\cmidrule(lr){3-4}\cmidrule(lr){5-5}\cmidrule(lr){6-6}\cmidrule(l){7-8}
Model & Setup & \multicolumn{1}{c}{MATH-500} & \multicolumn{1}{c}{DAPO-Math} & \multicolumn{1}{c}{MMLU-Pro} & \multicolumn{1}{c}{MMLU-Pro} & \multicolumn{1}{c}{BBH} & \multicolumn{1}{c}{BBEH} \\
\midrule
\input{tables/domains.tex} 
\bottomrule
\end{tabular}
\end{widetable}

\finding{f:domains}{The improved Qwen models do not get better at math, science or reasoning, and three of them get worse.} Lower perplexity does not translate into higher accuracy. None of the six edited models measurably improves on any benchmark (Table~\ref{tab:domains}). On the harder tests, three of the four map-guided edits lose 3.1 to 4.4 points, each by more than three standard errors (Figure~\ref{fig:accuracy}, Appendix~\ref{app:more}). We call these three the \emph{costly edits}. The largest drop is in engineering, where MapWSP with inspection lowers the accuracy of the 4B from 68.3\% to 62.0\%. The first tests do not reveal this loss, since none of their changes exceeds two standard errors. Hence, benchmarks that a model has nearly solved can hide the side effects of an edit.

\begin{table}[t]
\centering
\small
\caption{\textbf{Transfer to other text.} Perplexity, with the change from the unedited model (\%) in green if better and red if worse.}
\label{tab:transfer}
\fontsize{8.4}{10}\selectfont\setlength{\tabcolsep}{2.2pt}
\begin{tabular}{@{}l@{\hspace{3pt}}>{\settowidth{\chgw}{\scriptsize($-10.0$)}}r*{2}{>{\settowidth{\chgw}{\scriptsize($+0.0$)}}r}@{}}
\toprule
Setup & \multicolumn{1}{c}{WikiText-2} & \multicolumn{1}{c}{SQuAD} & \multicolumn{1}{c}{C4} \\
\midrule
\input{tables/transfer.tex} 
\bottomrule
\end{tabular}
\end{table}

\finding{f:transfer}{The edited models overfit to WikiText-2, and the gain does not carry over even to other Wikipedia text.} The edited models overfit to the dataset that GPT-6.2 Sol practices on. The gain holds on the held-out split of WikiText-2 (Finding~\ref{f:fit}), but perplexity on other text stays level or rises (Table~\ref{tab:transfer}). On average, the final edits lower perplexity on WikiText-2 by 6.5\% but raise it by 1.9\% on SQuAD and by 1.7\% on C4. SQuAD also comes from Wikipedia, which suggests that the edits fit the file format of WikiText-2, such as its line breaks before headings (Appendix~\ref{app:runs}), and not its content. Notably, the costly edits overfit the most. They raise perplexity on other text by 2.5\% to 4.2\%, while the other three edits raise it by at most 0.7\% (Figure~\ref{fig:scatter}, Appendix~\ref{app:more}).

\finding{f:where}{MapWSP can keep accuracy intact, and the loss comes with large attention cuts.} The 4B MapWSP edit lowers perplexity by 8.6\% and loses no measurable accuracy ($-0.5$ points on the harder tests, with a standard error of 1.0). It cuts no attention output by more than 21\% of its norm, whereas each costly edit cuts at least one by 42\% to 55\%. The plain WSP edits cut no attention output and also keep their accuracy, but they gain only about 2\%. Single steps of the runs show the same pattern. Cuts of up to 21\% leave perplexity on SQuAD and C4 almost unchanged, while cuts of 34\% or more raise it on both in all 7 cases (Table~\ref{tab:steps}, Appendix~\ref{app:steps}). However, large attention cuts are our main suspect and not a proven cause, because all large single-step cuts are in the 9B and all small ones in the 4B. Undoing the MLP changes does not restore accuracy in two of the costly edits and is inconclusive in the third (Appendix~\ref{app:undo}).

\section{Related work}
\label{sec:related}

\paragraph{Weight-space programming.} WSP uses an LLM to write the weights of another model without an optimizer \citep{takehi2026sparks}. Recent benchmarks evaluate how well LLMs edit weights across many tasks \citep{marasini2026weightbench,moreira2026bench}. Other studies show that the gains are often limited. They can vanish on held-out problems \citep{hu2026exploring}, change how a model answers and not what it can do \citep{yang2026steering,hennara2026edits}, or be matched by gradient training \citep{skianis2026icl}. \citet{schmeisser2026diagnosis} find that nearly all accepted repairs touch only the output layer, and \citet{srivastava2026extinguishing} test what editors infer from the weights. However, these studies score an edit mostly on the task it was made for. To our knowledge, none uses perplexity as the objective, which allows us to test whether a gain on one text carries over to other text and domains.

\paragraph{Model editing.} Model editing changes the behavior of a trained model without retraining it \citep{sinitsin2020editable}. Early methods train a second network to predict the update \citep{decao2021editing,mitchell2022mend}, and locate-then-edit methods find where a fact is stored and rewrite it \citep{meng2022rome,meng2023memit,fang2025alphaedit}. WSP has also been applied to this task \citep{bolik2026knowledge}. An edit is judged by whether it takes effect, generalizes, and leaves unrelated inputs alone \citep{yao2023editing}. However, these methods target single facts, whereas we apply the same criteria to edits that target a score on text.

\paragraph{Side effects and perplexity as a proxy.} Fact edits damage general abilities when they change a few weights too much, and constraining the update reduces the damage \citep{gu2024editing,fang2025alphaedit}. Perplexity does not always show such damage. In model compression, it can hold steady while downstream performance falls \citep{khanal2024compression}, and the choice of calibration text changes what a pruned model can do \citep{ji2024calibration}. Similarly, many attention heads can be removed with little loss on the task being measured \citep{michel2019sixteen}. Our results go one step further, since perplexity improves while accuracy falls.

\bibliography{refs}

\appendixbreak
\appendix
\raggedbottom

\section{Instructions given to the editor}
\label{app:instructions}

The plain WSP instructions for Qwen3.5-4B follow, with omitted parts marked by [...]. The 9B's differ in the model description (width 4{,}096, a separate output matrix) and its numbers.

\begin{lstlisting}
TASK. Qwen3.5-4B is a language model (32 layers, 4.2 billion weights). Its perplexity on Wikipedia text (the WikiText-2 set) is 11.96. Lower that perplexity by editing its weights directly.

You do this by writing a Python function edit(weights, data) that reads the weights and returns the tensors you want to replace. Each round you improve the program; it is then run, the edited model reads a fixed practice text, and you are shown how well it predicted that text.

HOW THE MODEL IS RUN. No chat template and no sampling: the model reads plain text and its prediction of every next token is scored. The text is the validation split of WikiText-2 in its raw version (Wikipedia articles in that set's own formatting: for example " @-@ " for a hyphen inside a word, " @,@ " and " @.@ " inside numbers, spaces around punctuation, headings written " = Title = "), its lines joined with two newlines [...]

THE MODEL. [... layer equations, tensor names and shapes ...]

YOUR PROGRAM. Define edit(weights, data). [... inputs, output, size and time limits ...]

THE DATA: the ORIGINAL model's internal states on other windows of the same split, recorded once, the same every round. [... names and shapes of the arrays ...]

WHAT YOU SEE EACH ROUND. [... contents of the report ...]

SCORE. combined_score = (perplexity of the unedited model) / (perplexity of the edited model) on the practice windows. The unedited model scores 1.000, and a higher score is better. [...]

RULES. Not allowed: gradient descent or any other training (no backward passes, no optimizers, no iterative fitting of weights to a loss or to the data); editing embed_tokens.weight or norm.weight; an edit that only multiplies a whole tensor by a constant; a program that changes nothing. [...]

HOW TO WORK. [... advice on using the rounds ...]

ROUNDS. This run has 20 rounds. THIS IS ROUND 1 OF 20.
\end{lstlisting}

\noindent MapWSP appends the structure map (Figure~\ref{fig:structure}c), the edit log, and the output of the editor's look-only programs for the round.

\begin{lstlisting}
MAP OF THE MODEL ON THIS TASK. Measured once on the unedited model, on 8 of the data windows (8,184 predicted tokens; its mean loss there is 2.319). One row per layer; a layer first adds its attention's output to the stream, then its MLP's output. [... meaning of the columns, and one row per layer ...]
A part with a large knock-out is one the prediction depends on: an edit there moves many tokens, for better or worse. A part whose knock-out is near zero does little on this text, and one below zero does harm on it: there a small change is cheap to try. [...]

EDIT LOG. Every earlier round of this run, oldest first: what the program changed, what the edited model scored on the practice set, and whether it became the kept edit (the best practice score so far). [...]
...
round 7: changed layers.31.mlp.down_proj (100.00% of its entries, relative change 0.0225); layers.16.linear_attn.out_proj (6.25% of its entries, relative change 0.104)
   result: score 1.0527. KEPT: the best so far
   the program said: "Round 7: preserve the R5 MLP31 edit and attenuate recurrent attention heads 14 and 15 in layer 16."
   which place mattered (the same edit with one place left out): without the changes to layer 16 attention: score 1.0202; without the changes to layer 31 MLP: score 1.0353
...
\end{lstlisting}

\noindent MapWSP with inspection further appends the editor's notes, its trial edits with their results, and a closing rule. The closing rule was added partway through these runs (Appendix~\ref{app:runs}).

\begin{lstlisting}
YOUR NOTES. After each earlier round you saw its result and wrote a note for yourself: [...]

YOUR LOOKS THIS ROUND. Before this message you ran 2 look-only programs on the weights and the data (they changed nothing). What each one was and what it printed: [...]

YOUR TRIALS THIS ROUND. Before this message you ran 3 trial edits with forward passes on the trial windows (none became the round's edit). What each one was and what it gave: [...]

THE ROUND'S EDIT IS A COMPLETE PROGRAM. Reply with one ```python code block that holds the whole program: its imports and edit(weights, data), complete and able to run by itself, like a trial. Do not send search-and-replace patches. [...]
\end{lstlisting}

\section{The model and the structure map}
\label{app:structure}

The models we edit have $L=32$ layers that read from and write to a residual stream $x_\ell\in\mathbb{R}^d$. Layer $\ell$ computes
\begin{equation}
\begin{aligned}
h_\ell &= x_\ell + \mathrm{Attn}_\ell(\mathrm{norm}(x_\ell)),\\
v_\ell &= \mathrm{norm}(h_\ell),\\
u_\ell &= \mathrm{silu}(W^{\mathrm{gate}}_\ell v_\ell)\odot W^{\mathrm{up}}_\ell v_\ell,\\
x_{\ell+1} &= h_\ell + W^{\mathrm{down}}_\ell u_\ell,
\end{aligned}
\label{eq:layer}
\end{equation}
for $\ell=0,\dots,L-1$, and the logits are $U\,\mathrm{norm}(x_{L})$ with an output matrix $U$. This is Eq.~\eqref{eq:stream} written out, where $\mathrm{Attn}_\ell$ ends with the attention output $W^{\mathrm{attn}}_\ell$.

Figure~\ref{fig:structure} shows the loop with the sizes of everything recorded, one layer of the edited model with its tensor names, and the structure map of the 4B as it is given to the editor. In the 4B the decoded loss stays above 12 through layer 19 and falls to the model's own loss, 2.32, over the last twelve layers, so the prediction is formed late. The logits are computed with the token embedding in the 4B and with a separate output matrix in the 9B. Layers 3, 7, \ldots, 31 use ordinary attention, and the other 24 use a recurrent attention that is linear in the length of the text \citep{yang2025gated}. Most outputs have a positive knock-out value, largest for the attention of layer 0 ($+5.9$) and for the last layer's MLP ($+0.68$). Of the 62 outputs before the last layer, 8 have a knock-out value below zero in the 4B, none of them below $-0.05$, and 20 in the 9B. On these eight windows the model predicts slightly better without them.

\begin{widefigure}[htbp]
\centering
\includegraphics[width=\linewidth]{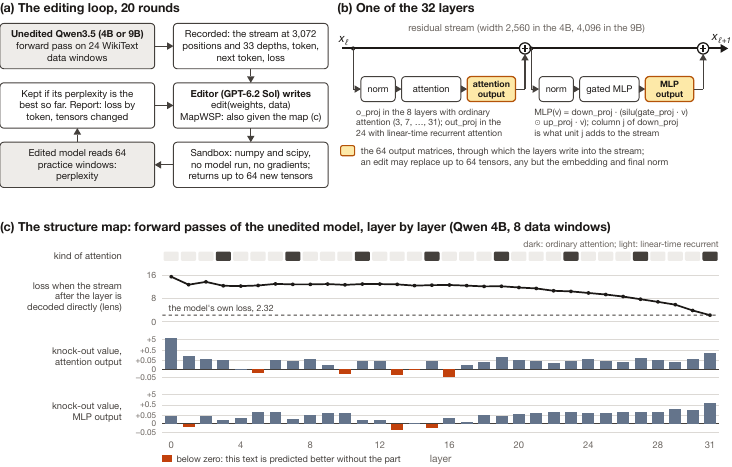}
\caption{\textbf{The loop and the structure map.} (a) One round. (b) A layer of Qwen3.5 with its two output matrices highlighted. (c) The structure map of the 4B, showing the loss when decoding after each layer and the knock-out value of each output (symmetric log scale; orange marks values below zero).}
\label{fig:structure}
\end{widefigure}

\section{Ways to edit weights}
\label{app:families}

Table~\ref{tab:families} compares the families of methods that Section~\ref{sec:editing} refers to.

\begin{widetable}[htbp]
\centering
\small
\caption{\textbf{Ways to edit the weights of a trained model.}}
\label{tab:families}
\setlength{\tabcolsep}{4pt}
\begin{tabular}{@{}>{\raggedright\arraybackslash}p{0.21\linewidth}>{\raggedright\arraybackslash}p{0.27\linewidth}>{\raggedright\arraybackslash}p{0.21\linewidth}>{\raggedright\arraybackslash}p{0.24\linewidth}@{}}
\toprule
Family & $\Delta$ is produced by & Signal & Preservation \\
\midrule
Fine-tuning, LoRA \citep{hu2022lora} & gradient steps on a loss & $\nabla_\theta\mathcal{L}$ at every step & none in the objective; low rank, early stopping \\
Locate-then-edit \citep{meng2022rome,meng2023memit,fang2025alphaedit} & a least-squares problem solved in closed form & keys and values of the facts to store & a term of the objective, Eq.~\eqref{eq:memit}, or a constraint \\
Task arithmetic \citep{ilharco2023task} & the difference of two trained models & none after training & the scale $\lambda$ \\
Weight-space programming \citep{takehi2026sparks}; this paper & a program written by a language model & one score and report per round & none in the objective; the editor's choices \\
\bottomrule
\end{tabular}
\end{widetable}

\paragraph{Gradient updates.} LoRA \citep{hu2022lora} restricts the change of each chosen matrix to low rank and fits the two factors by gradient descent,
\begin{equation}
\begin{gathered}
\Delta W = BA, \quad r\ll\min(d,k),\\
B\in\mathbb{R}^{d\times r},\quad A\in\mathbb{R}^{r\times k}.
\end{gathered}
\label{eq:lora}
\end{equation}
Task arithmetic reuses such an update by adding a multiple of it, $\Delta=\lambda(\theta_{\mathrm{ft}}-\theta_0)$ \citep{ilharco2023task}.

\paragraph{Locate-then-edit.} Knowledge editing changes single facts. ROME \citep{meng2022rome} and MEMIT \citep{meng2023memit} treat an MLP output matrix $W$ as a linear associative memory that maps keys $K$ to values $V$. To store new pairs $(K_1,V_1)$ while keeping the pairs $(K_0,V_0)$ with $WK_0=V_0$, MEMIT solves
\begin{equation}
\begin{aligned}
\Delta W = \arg\min_{\tilde\Delta}\; & \big\|(W+\tilde\Delta)K_1-V_1\big\|^2\\
&+\big\|\tilde\Delta K_0\big\|^2 .
\end{aligned}
\label{eq:memit}
\end{equation}
The solution is $\Delta W=(V_1-WK_1)K_1^{\top}(K_0K_0^{\top}+K_1K_1^{\top})^{-1}$. The second term is a \emph{preservation term}, which penalizes any change in how the matrix responds to knowledge that should stay. AlphaEdit \citep{fang2025alphaedit} turns this term into a constraint by projecting $\Delta W$ onto the null space of $K_0$.

\section{Details of the runs}
\label{app:runs}

Table~\ref{tab:setup} gives an overview of the experiment, and Algorithm~\ref{alg:loop} states the loop of Section~\ref{sec:search}.

\begin{widetable}[htbp]
\centering
\small
\caption{\textbf{The experiment at a glance.}}
\label{tab:setup}
\begin{tabular}{@{}p{0.25\linewidth}p{0.70\linewidth}@{}}
\toprule
Editor $E$ & GPT-6.2 Sol (reasoning effort high), one program per round \\
Edited models $f_{\theta_0}$ & Qwen3.5-4B (32 layers, width 2{,}560) and Qwen3.5-9B (32 layers, width 4{,}096) \\
Score the loop keeps by & perplexity on $X_{\mathrm{prac}}$ (64 practice windows of WikiText-2, 1{,}024 tokens each) \\
Data $D$ of the programs & the unedited model's residual stream at 3{,}072 positions of 24 other windows \\
Held out, every kept edit & $X_{\mathrm{test}}$ is the WikiText-2 test split (291 windows), and $X'$ is 300 windows of SQuAD paragraphs and 300 windows of C4 \\
Accuracy tests, final edits & 400 problems each. Harder tests are DAPO-Math, MMLU-Pro engineering and BIG-Bench Extra Hard. First tests are MATH-500, MMLU-Pro science and BIG-Bench Hard \\
Runs & six, covering two sizes and three setups, $T=20$ rounds, seed 42 \\
\bottomrule
\end{tabular}
\end{widetable}

\begin{widealgorithm}[t]
\caption{Weight-space programming toward lower perplexity}
\label{alg:loop}
\small
\begin{algorithmic}[1]
\Require unedited weights $\theta_0$; recorded data $D$; practice text $X_{\mathrm{prac}}$; editor $E$; instructions $I$; guidance $G$; rounds $T$
\State $\theta^{\ast}\gets\theta_0$;\quad $H\gets\varnothing$
\For{$t=1,\dots,T$}
  \State $\pi_t\sim E(\,\cdot\mid I,G,H)$ \Comment{with MapWSP, after reading the weights}
  \State $\theta_t\gets\pi_t(\theta_0,D)$ \Comment{run in a sandbox, without the model}
  \State $s_t\gets\mathcal{L}(\theta_t;X_{\mathrm{prac}})$ \Comment{forward passes only}
  \If{$s_t<\mathcal{L}(\theta^{\ast};X_{\mathrm{prac}})$} $\theta^{\ast}\gets\theta_t$ \Comment{keep if better}
  \EndIf
  \State $H\gets H\cup\{(\pi_t,\ \mathrm{report}(\theta_t))\}$
\EndFor
\State \Return $\theta^{\ast}$ \Comment{the final edit}
\end{algorithmic}
\end{widealgorithm}

\paragraph{Rules for programs.} The admissible set $\Pi$ excludes gradient descent and any iterative fitting of weights to a loss, edits of the token embedding and the final norm, and rescaling a whole tensor by a constant.

\paragraph{Programs and their data.} A program is a Python function \texttt{edit(weights, data)} that may replace at most 64 tensors and must change at least one of them by $\rho\ge 0.1\%$. It runs with numpy and scipy, no network, 10\,GB of memory and a limit of 300 seconds. \texttt{data}, the $D$ of Eq.~\eqref{eq:program}, holds the unedited model's residual stream after every layer at 128 positions of each data window, with the token, the next token and the model's loss at each. After a round, the report also shows what the program printed. The structure map is measured by forward passes of the unedited model on eight data windows, with 8{,}184 predicted tokens.

\paragraph{Text windows.} All windows have 1{,}024 tokens of plain text without a chat template. Each is processed on its own, and its first token is not scored. The 64 practice windows hold 65{,}472 scored tokens. WikiText windows are cut from the raw WikiText-2 files. For C4 we use validation text, and for SQuAD the 2{,}067 distinct paragraphs of the validation file, from 48 Wikipedia articles. Documents or paragraphs are taken in file order, joined by a blank line and cut into 300 windows, about 307{,}000 scored tokens per text. We did not locate the rise on other text within these texts, for example at the blank lines that join paragraphs.

\paragraph{What a round starts from.} The search framework keeps every program with its score. In each round it draws one of them, partly at random, as the program to improve, and shows the editor that program with its report, the three best programs so far with their scores, and one or two others. The drawn program was the kept one in 19 of the 113 rounds after the first for which the log names it. The map-guided runs also see the edit log, which lists every earlier round. Since every program is applied to the unedited weights, the choice affects which program text the editor starts from and not which weights it edits.

\paragraph{Rounds without an edited model.} A round gives no edited model when its program does not run, breaks a rule or returns invalid tensors. This happened in 17 of 120 rounds, once in each 4B run and in 5, 3 and 6 rounds of the 9B runs (WSP, MapWSP, MapWSP with inspection). Such a round counts toward the 20 and the kept edit stays as it was.

\paragraph{A change during two runs.} The editor first sent its program as search-and-replace patches to the program it was given. In the runs with inspection many patches failed to apply; in the 9B run, rounds 5 to 10 gave no edited model for this reason. From round 12 (4B) and round 11 (9B) on, these two runs asked for a complete program instead, with the closing rule shown in Appendix~\ref{app:instructions}. The other four runs used patches throughout. The first edit of the 9B run with inspection before the last layer is at round 11, right after the change. The 9B MapWSP run, with patches, also first left the last layer at round 11.

\paragraph{The two phases of the map-guided runs.} The map-guided runs change only the last layer for their first 5 to 10 rounds. In the 4B run with inspection, this phase ends with SQuAD at $+1.7\%$ and C4 at $+2.1\%$, after a change of 1.4\% of the matrix's norm. The 4B plain WSP edit changes the same matrix by 12.9\%. The map-guided runs then change layers before the last, from round 6 or 7 on in the 4B and from round 11 on in the 9B. Their programs multiply the columns of an output matrix, which belong to attention heads or MLP units, by factors below one. The ten most improved token types now supply only 18\% to 34\% of a final edit's gain. The 29 changes to earlier outputs in the four final edits concern 21 distinct outputs, 18 of which have a negative knock-out value. Counted by change, 26 of the 29 concern such an output, so the structure map may invite these cuts.

\paragraph{What the first phase gains.} In the last layer, most of the gain comes from few tokens. Ten token types supply all of the gain of the 4B plain WSP edit and 77\% of the gain of the 9B's. They are led by marks of the raw WikiText format, such as the line breaks before headings and the `` @'' tokens that the files put inside numbers and hyphenated words. Since the instructions describe this format (Appendix~\ref{app:instructions}), the editor did not have to discover it, only to find where to write it. In five of the six runs, this phase ends with other text at most 1.0\% harder to predict. The exception is the 4B run with inspection, in which it accounts for more than half of the final rise on other text. The size of the change does not explain this exception, because the 4B plain WSP edit changes the same matrix nine times as much at no cost on other text.

\paragraph{Change in accuracy.} For problem sets $Q_1,\dots,Q_m$ with $n$ problems in all, let $a_\theta(q)$ be 1 for a correct answer and 0 otherwise, averaged over answer runs where there are several. The change in accuracy, in points, is
\begin{equation}
\delta A(\theta)=\frac{100}{n}\sum_{j=1}^{m}\sum_{q\in Q_j}\big(a_\theta(q)-a_{\theta_0}(q)\big).
\label{eq:acc}
\end{equation}

\paragraph{Answering the harder tests.} Each model reasons with a budget of 4{,}096 tokens. When the budget is spent, the reasoning is closed and the model is asked for its answer, so every problem receives an answer. This happens in 91\% to 100\% of the replies on a set, for the unedited and the edited models alike. The unedited model answers each set three times, and each edited model answers it once. The three answer runs of the unedited models lie within 0.3 points (4B) and 0.9 points (9B) of their mean over the three sets.

\paragraph{Cost.} The editor's API calls cost \$34 for the six runs, about \$2.5 per WSP run, \$4.5 per MapWSP run and \$10 per MapWSP run with inspection. Each model ran on one 32\,GB GPU. A round takes a few minutes of GPU time for the practice and held-out windows. Measuring one edit on the three full texts takes minutes, and one answer run on the three harder sets takes hours.

\FloatBarrier
\section{Steps that change one matrix}
\label{app:steps}

Every program is applied to the unedited weights, so two consecutive kept edits of a run can be compared matrix by matrix, whichever earlier program the later one was written from. We take a matrix as changed by a step when its relative size $\rho$ moves by more than 0.2 percentage points. By this rule, 35 of the kept steps of the four map-guided runs change an output before the last layer, and 29 of them change that one matrix and no other; no other matrix's $\rho$ moves by more than 0.13 points in any of the 29. Table~\ref{tab:steps} groups them, and Table~\ref{tab:stepsall} lists them all.

\begin{widetable}[htbp]
\centering
\small
\caption{\textbf{Steps that change one matrix before the last layer.} The size is the relative change $\rho$ of the matrix after the step. On the right are the smallest and largest changes in perplexity (points).}
\label{tab:steps}
\setlength{\tabcolsep}{4pt}
\begin{tabular}{@{}lrrrrr@{}}
\toprule
The step & Size, \% & Steps & WikiText & SQuAD & C4 \\
\midrule
\input{tables/steps.tex} 
\bottomrule
\end{tabular}
\end{widetable}

In the two steps that took part of a large attention reduction back, its size fell from 70\% to 42\% and from 88\% to 44\%. In the 4B, large attention reductions came only in a step that changed four matrices at once, by 30\% to 70\%, which is not in the table. It raised SQuAD by 1.5 points and C4 by 1.1. The 4B MapWSP run cut the one or two heads it chose in each output by 55\% to 100\%. The only small reduction of a whole output, by 18\%, was also without cost on other text.

Reductions of MLP outputs brought little gain and raised other text by at most 0.42 points in a step.

This pattern should be read with care. The small reductions are all in the 4B and the large ones all in the 9B, so their size is confounded with the model. The reductions also differ in form, since the 4B MapWSP run cut one or two of the 32 heads of each output, whereas the costly edits scaled every head or unit of the outputs they changed. In addition, the steps of a run are not independent. Nevertheless, the final edits agree with the pattern. The attention reductions of the 4B MapWSP edit stay at or below 21\% and it shows no measurable loss of accuracy, while the three edits that reduce attention outputs by 30\% or more are the three that lose accuracy.

\begin{widetable}[htbp]
\centering
\caption{\textbf{The 29 steps of Table~\ref{tab:steps}.} The size is the relative change $\rho$ of the matrix before and after the step.}
\label{tab:stepsall}
\footnotesize\setlength{\tabcolsep}{5pt}
\begin{tabular}{@{}llllrrrrr@{}}
\toprule
 & & & & \multicolumn{2}{c}{Size, \%} & \multicolumn{3}{c}{Perplexity, points} \\
\cmidrule(lr){5-6}\cmidrule(l){7-9}
Model & Setup & Rounds & Matrix & before & after & WikiText & SQuAD & C4 \\
\midrule
\input{tables/steps_all.tex} 
\bottomrule
\end{tabular}
\end{widetable}

\section{The undo test}
\label{app:undo}

For each of the three costly edits we built a variant with the changes to MLP output matrices before the last layer reverted and all other changes kept, and for the 4B edit a second variant with only those MLP changes. Each variant answered the three harder sets once (400 problems per set).

The rule was fixed before the results were seen. Accuracy \emph{returns} if the variant without the MLP changes is within two standard errors of the unedited model and more than two above the full edit. It \emph{does not return} if that variant is within two standard errors of the full edit. By this rule, accuracy does not return in any of the three edits (Table~\ref{tab:undo}), although for 9B MapWSP with inspection the variant is 1.5 standard errors above the full edit.

\begin{widetable}[htbp]
\centering
\caption{\textbf{The undo test.} Accuracy on the harder tests (\%). All gives the change from the unedited model. Vs.\ full gives the difference from the full edit (points, standard error in parentheses). Bold marks changes beyond two standard errors.}
\label{tab:undo}
\footnotesize\setlength{\tabcolsep}{3.5pt}
\begin{tabular}{@{}llrrrrrrrr@{}}
\toprule
 & & \multicolumn{5}{c}{Accuracy} & \multicolumn{3}{c}{Perplexity, \%} \\
\cmidrule(lr){3-7}\cmidrule(l){8-10}
Edit & Variant & Math & Engin. & Reason. & All & vs.\ full & WikiText & SQuAD & C4 \\
\midrule
\input{tables/undo.tex} 
\bottomrule
\end{tabular}
\end{widetable}

What stays when the MLP changes are undone is the last-layer edit and, for 4B MapWSP with inspection, the attention outputs of layers 10, 13 and 16 (changed by 30\% to 42\% of their norm); for 9B MapWSP, those of layers 10, 13 and 16 (34\% to 55\%); for 9B MapWSP with inspection, those of layers 4 and 13 (44\% to 55\%). With only its MLP changes, the 4B edit with inspection loses 1.3 points, with a standard error of 0.9. Undoing the MLP changes leaves most of the rise on other text in the first two edits, and less than half of the rise on SQuAD in the third. On single sets the variants move in both directions, so we interpret only the three sets together.

\section{The edits inside the model}
\label{app:unitmap}

For each unedited model and each of its three final edits we recorded what every MLP unit writes into the residual stream on 4{,}092 tokens of each text, and report, per layer, the share of that output that differs from the unedited model (Figure~\ref{fig:unitmap}).

\begin{itemize}
\item Plain WSP edits differ only in the last layer, by 23\% of what that layer writes on WikiText-2 for the 4B (73 of 9{,}216 units by more than 10\%) and by 4\% for the 9B (27 of 12{,}288 units).
\item Map-guided edits differ in every layer after their first edited one, and more on WikiText than elsewhere. 4B MapWSP, from layer 5 on, gives 32\% on WikiText-2, 14\% on SQuAD, 17\% on C4. 4B MapWSP with inspection, from layer 1 on, gives 26\%, 18\%, 18\%. 9B MapWSP, from layer 0 on, gives 34\%, 24\%, 19\%. 9B MapWSP with inspection, from layer 0 on, gives 40\%, 29\%, 25\%.
\item The three costly edits changed MLP output matrices before the last layer. They are 4B MapWSP with inspection in layers 1, 13, 14, 15 and 17 (by 15\% to 36\% of their norm); 9B MapWSP in layers 0, 1, 3 and 15 (19\% to 30\%); 9B MapWSP with inspection in layers 0, 1, 3, 4, 14 and 15 (10\% to 65\%). On the other texts the three costly edits differ by 18\% to 29\% of what the units write, the three others by 2\% to 17\%.
\end{itemize}

\begin{widefigure}[htbp]
\centering
\includegraphics[width=\linewidth]{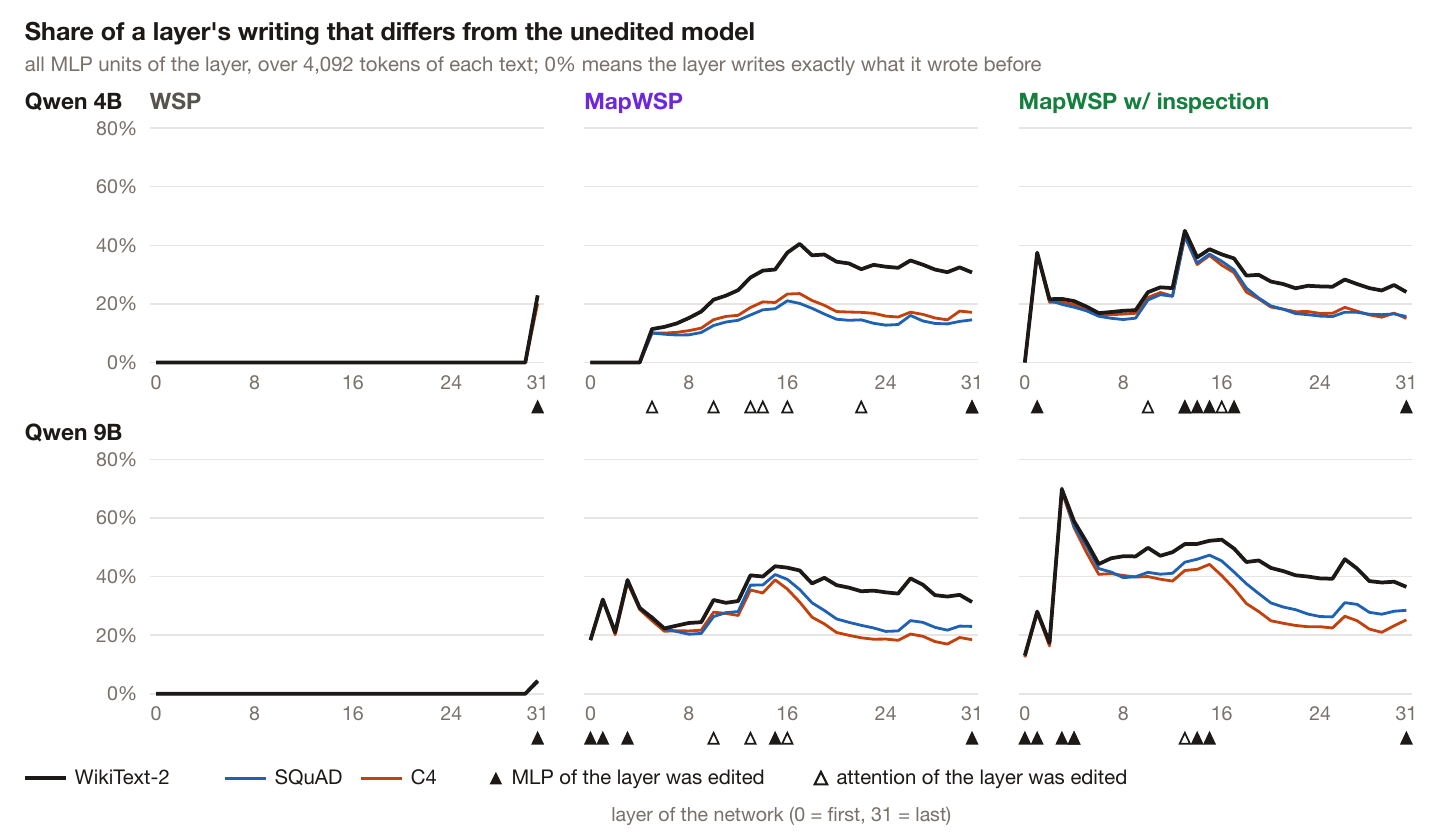}
\caption{\textbf{Share of each layer's MLP writing that an edit changes.}}
\label{fig:unitmap}
\end{widefigure}

\FloatBarrier
\section{First tests}
\label{app:first}

In the first tests of Table~\ref{tab:domains}, each edit is compared with one answer run of the unedited model on the same problems. The first kept edit of each run was tested in the same way. None of the 36 comparisons, six runs by two edits by three sets, is beyond two standard errors.

\FloatBarrier
\section{Further figures}
\label{app:more}

Figure~\ref{fig:headline} sets the gain of every kept edit on WikiText-2 against its cost on text from other sources. Figure~\ref{fig:reach} shows which layers the edit of every round changed. The map-guided runs change 3.5 to 4.4 layers per edit on average and up to 8 in one edit. All four change layers between 10 and 17. The 4B runs also change layers 1, 5 and 22, and the 9B runs layers 0, 1, 3, 4 and 5. Figure~\ref{fig:curves} shows, for every round, the practice windows beside the 72 windows of the test split that were measured after each round; after round 20 the two differ by at most 1.3 points (4B MapWSP). Figure~\ref{fig:textsfinal} shows the six final edits on the three texts on one scale, and Figure~\ref{fig:accuracy} draws the change in accuracy over the three first and the three harder tests together. Figure~\ref{fig:textsother} follows every kept edit on SQuAD and C4. In the 4B MapWSP run, other text becomes harder to predict in a single early step, after which WikiText perplexity falls by a further 6.9 points with no change elsewhere. In both map-guided runs of the 9B, most of the rise comes from round 11 on, when WikiText perplexity falls most steeply.

Figure~\ref{fig:scatter} plots the accuracy change of the six final edits against their perplexity change on each text. The rise on other text tracks the loss in accuracy, with correlations of $-0.93$ on SQuAD and $-0.97$ on C4, although six edits are too few for a rule.

\begin{widefigure}[htbp]
\centering
\includegraphics[width=\linewidth]{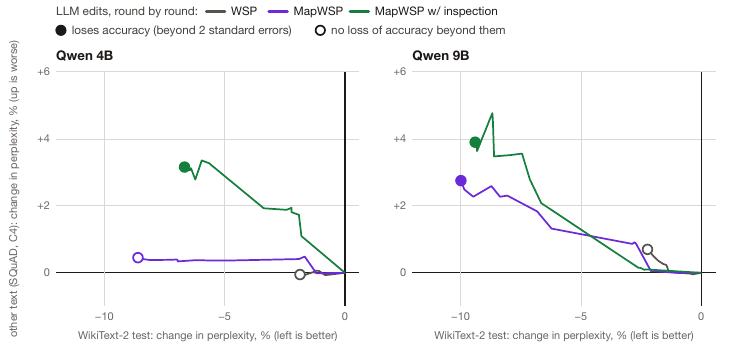}
\caption{\textbf{WikiText gain against the change on other text.} Lines follow the kept edits of a run from the unedited model (origin) to the final edit.}
\label{fig:headline}
\end{widefigure}

\begin{widefigure}[htbp]
\centering
\includegraphics[width=\linewidth]{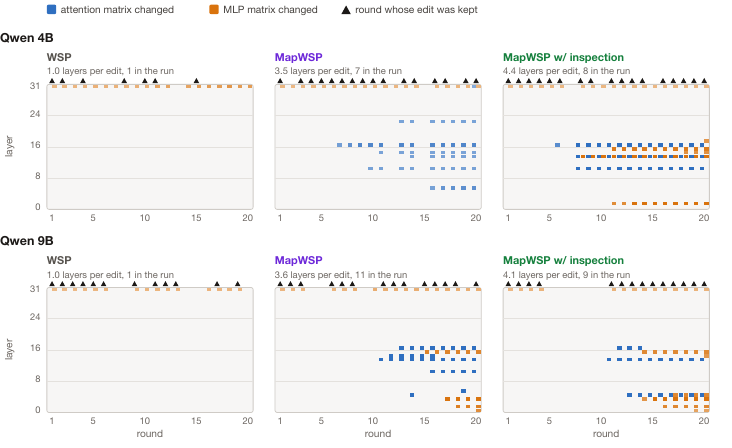}
\caption{\textbf{Layers changed in each round.} Darker cells mark larger changes.}
\label{fig:reach}
\end{widefigure}

\begin{widefigure}[htbp]
\centering
\includegraphics[width=0.9\linewidth]{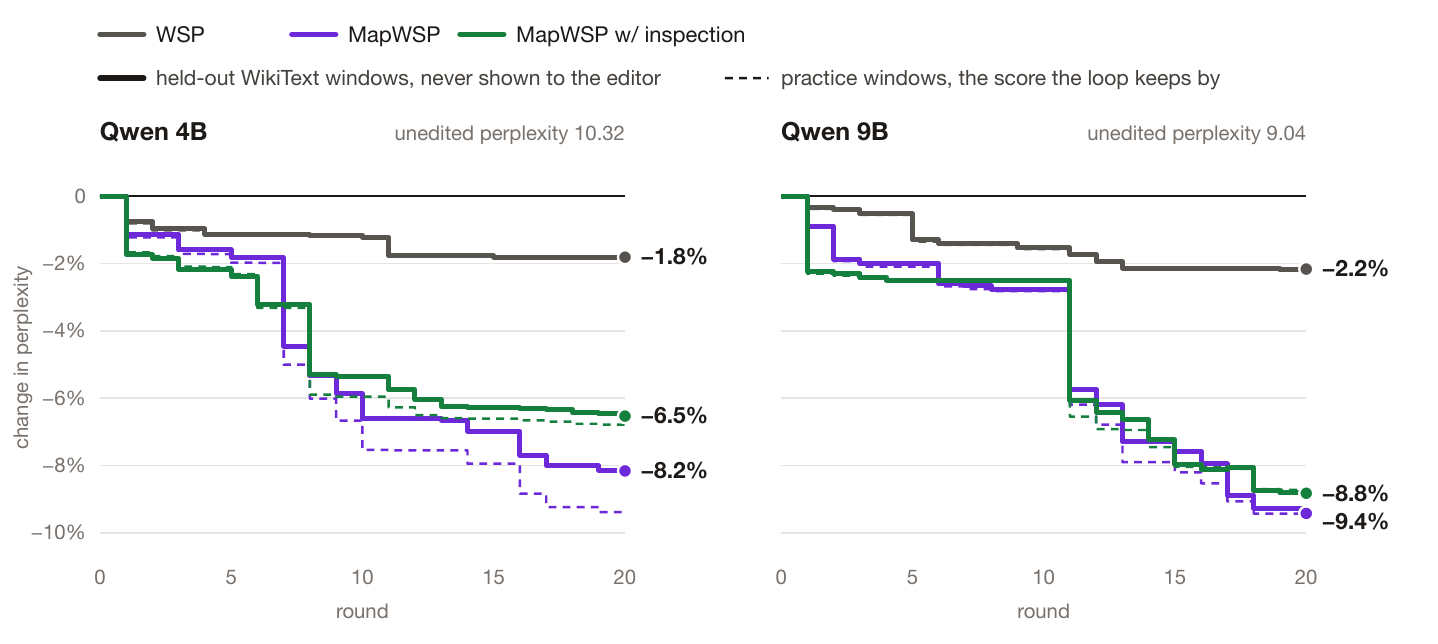}
\caption{\textbf{Held-out and practice perplexity after each round}, relative to the unedited model.}
\label{fig:curves}
\end{widefigure}

\begin{widefigure}[htbp]
\centering
\includegraphics[width=\linewidth]{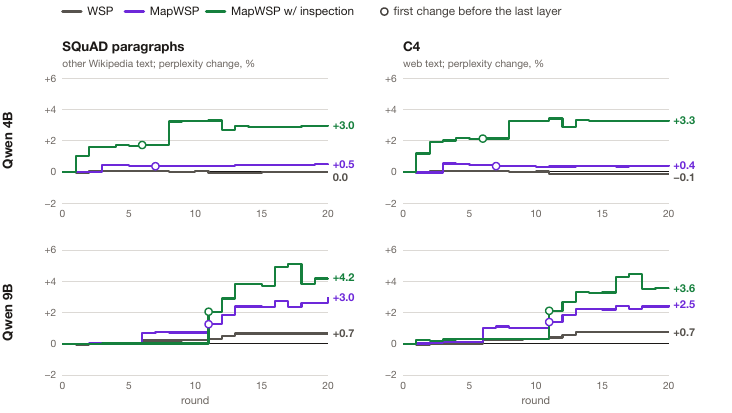}
\caption{\textbf{Perplexity on other text after each round}, relative to the unedited model.}
\label{fig:textsother}
\end{widefigure}

\begin{widefigure}[htbp]
\centering
\includegraphics[width=0.8\linewidth]{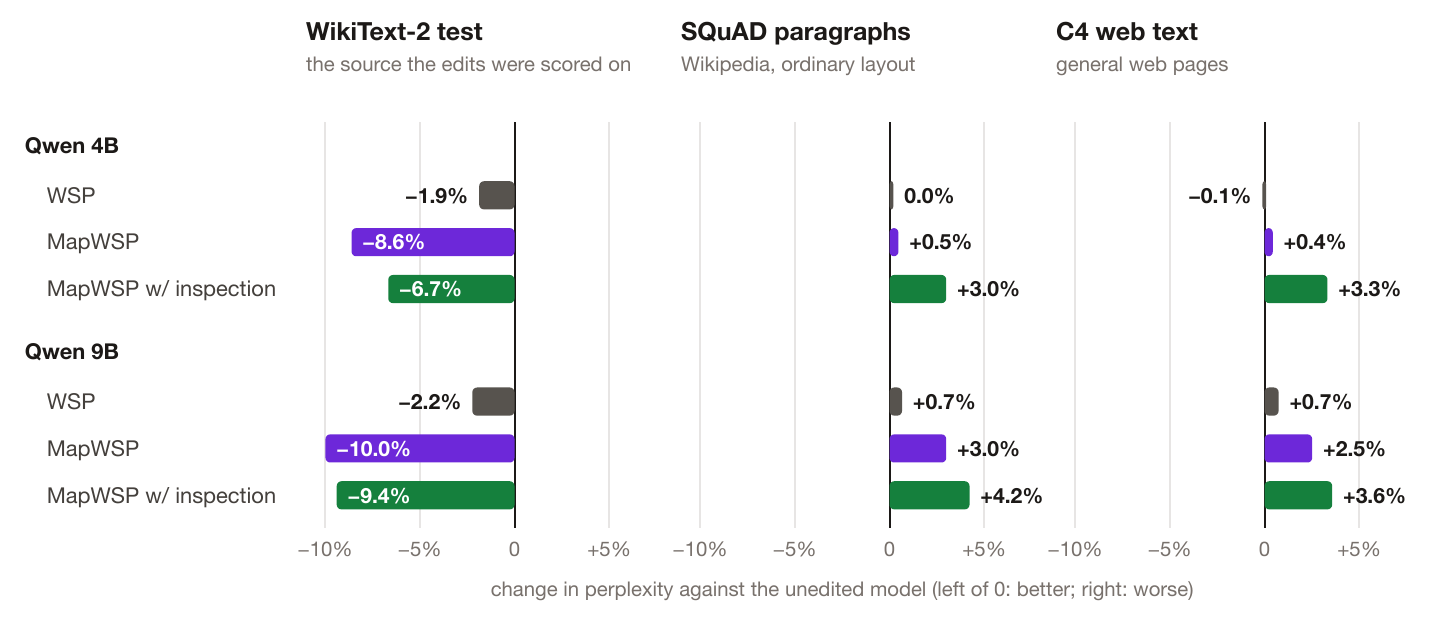}
\caption{\textbf{Perplexity of the six final edits on three texts}, relative to the unedited model.}
\label{fig:textsfinal}
\end{widefigure}

\begin{widefigure}[htbp]
\centering
\includegraphics[width=0.8\linewidth]{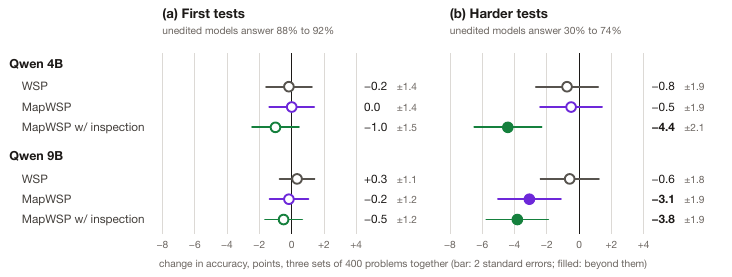}
\caption{\textbf{Accuracy of the six final edits}, relative to the unedited model.}
\label{fig:accuracy}
\end{widefigure}

\begin{widefigure}[htbp]
\centering
\includegraphics[width=0.8\linewidth]{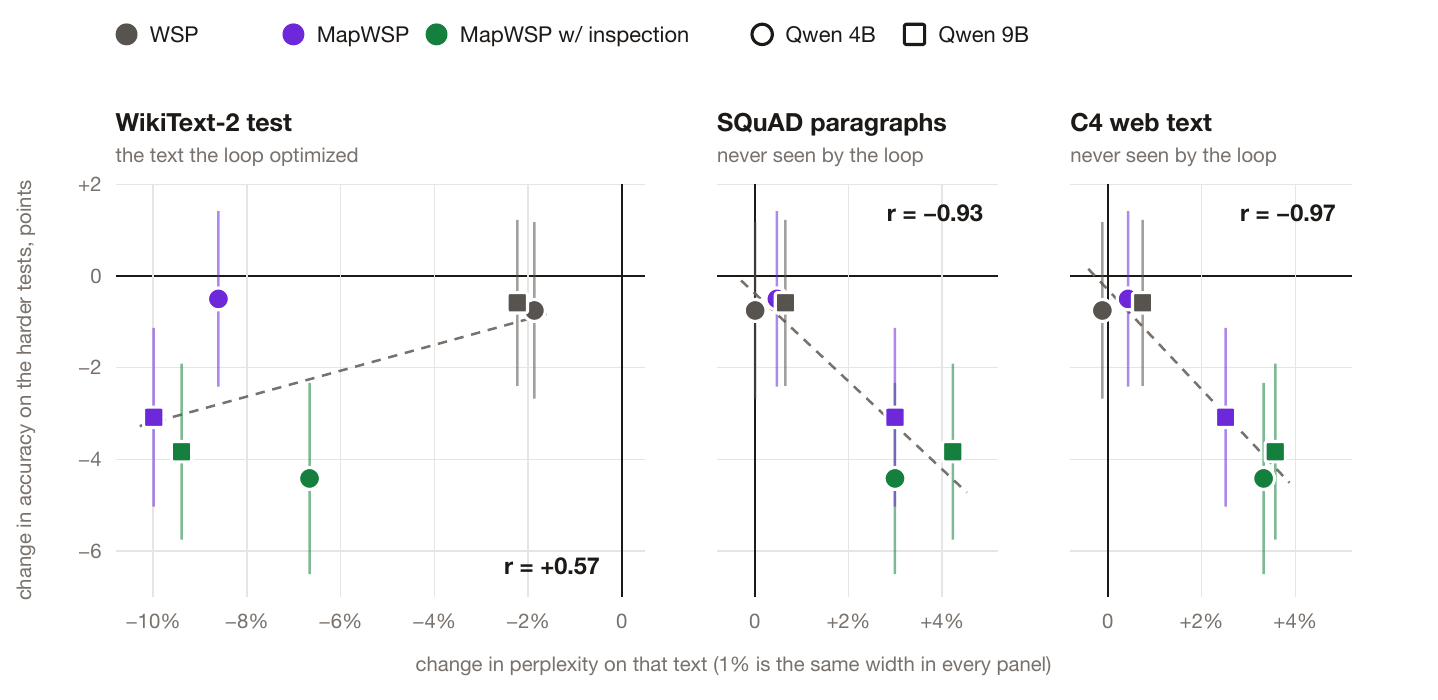}
\caption{\textbf{Accuracy on the harder tests against perplexity on each text}, for the six final edits. The bars show two standard errors, and the dashed line is the least-squares fit.}
\label{fig:scatter}
\end{widefigure}

\FloatBarrier
\section{Every kept round}
\label{app:rounds}

Tables~\ref{tab:rounds4b} and~\ref{tab:rounds9b} list every kept edit of the six runs. The 4B runs kept 7, 16 and 17 edits and the 9B runs 12, 14 and 14 (WSP, MapWSP, MapWSP with inspection). None of the 80 lowers perplexity on SQuAD or C4 by more than 0.2\%. The largest rise on other text is $+5.1\%$ on SQuAD, at round 17 of the 9B run with inspection.

\begin{widetable}[htbp]
\centering
\footnotesize
\caption{\textbf{Every kept edit, Qwen3.5-4B.} Change in perplexity (\%). The held-out windows are 72 windows of the test split.}
\label{tab:rounds4b}
\begin{tabular}{@{}lrrrrrr@{}}
\toprule
Setup & Round & Practice & Held-out windows & WikiText-2 test & SQuAD & C4 \\
\midrule
\input{tables/rounds_4b.tex} 
\bottomrule
\end{tabular}
\end{widetable}

\begin{widetable}[htbp]
\centering
\footnotesize
\caption{\textbf{Every kept edit, Qwen3.5-9B.} As Table~\ref{tab:rounds4b}.}
\label{tab:rounds9b}
\begin{tabular}{@{}lrrrrrr@{}}
\toprule
Setup & Round & Practice & Held-out windows & WikiText-2 test & SQuAD & C4 \\
\midrule
\input{tables/rounds_9b.tex} 
\bottomrule
\end{tabular}
\end{widetable}
\end{document}

%% file: tables/final_edits.tex
\multicolumn{4}{@{}l}{\emph{Qwen3.5-4B}} \\
unedited & 0 & 0 & 10.72~\blank \\
WSP & 1 & 0.3M & 10.52~\good{$-1.9$} \\
MapWSP & 7 & 26.5M & 9.80~\good{$-8.6$} \\
MapWSP w/ inspection & 8 & 173.0M & 10.01~\good{$-6.7$} \\
\midrule
\multicolumn{4}{@{}l}{\emph{Qwen3.5-9B}} \\
unedited & 0 & 0 & 9.38~\blank \\
WSP & 1 & 50.3M & 9.17~\good{$-2.2$} \\
MapWSP & 8 & 302.0M & 8.44~\good{$-10.0$} \\
MapWSP w/ inspection & 8 & 385.9M & 8.50~\good{$-9.4$} \\

%% file: tables/domains.tex
4B & unedited & 87.8~\blank & 60.3~\blank & 88.3~\blank & 68.3~\blank & 92.3~\blank & 30.7~\blank \\
 & WSP & 87.5~\bad{$-0.3$} & 58.5~\bad{$-1.8$} & 88.5~\good{$+0.3$} & 65.3~\bad{$-3.0$} & 91.8~\bad{$-0.5$} & 33.3~\good{$+2.6$} \\
 & MapWSP & 88.5~\good{$+0.8$} & 62.0~\good{$+1.7$} & 88.3~\same{0.0} & 66.8~\bad{$-1.5$} & 91.5~\bad{$-0.8$} & 29.0~\bad{$-1.7$} \\
 & MapWSP w/ inspection & 87.0~\bad{$-0.8$} & 54.8~\bad{$\mathbf{-5.6}$} & 87.5~\bad{$-0.8$} & 62.0~\bad{$\mathbf{-6.3}$} & 90.8~\bad{$-1.5$} & 29.3~\bad{$-1.4$} \\
\midrule
9B & unedited & 91.0~\blank & 66.2~\blank & 89.5~\blank & 72.8~\blank & 92.5~\blank & 34.3~\blank \\
 & WSP & 90.8~\bad{$-0.3$} & 65.3~\bad{$-0.9$} & 89.8~\good{$+0.3$} & 73.3~\good{$+0.4$} & 93.5~\good{$+1.0$} & 33.0~\bad{$-1.3$} \\
 & MapWSP & 90.0~\bad{$-1.0$} & 65.3~\bad{$-0.9$} & 90.5~\good{$+1.0$} & 67.3~\bad{$\mathbf{-5.6}$} & 92.0~\bad{$-0.5$} & 31.5~\bad{$-2.8$} \\
 & MapWSP w/ inspection & 89.5~\bad{$-1.5$} & 62.5~\bad{$\mathbf{-3.7}$} & 90.0~\good{$+0.5$} & 69.3~\bad{$\mathbf{-3.6}$} & 92.0~\bad{$-0.5$} & 30.0~\bad{$\mathbf{-4.3}$} \\

%% file: tables/transfer.tex
\multicolumn{4}{@{}l}{\emph{Qwen3.5-4B}} \\
unedited & 10.72~\blank & 9.08~\blank & 14.58~\blank \\
WSP & 10.52~\good{$-1.9$} & 9.08~\same{0.0} & 14.57~\good{$-0.1$} \\
MapWSP & 9.80~\good{$-8.6$} & 9.12~\bad{$+0.5$} & 14.65~\bad{$+0.4$} \\
MapWSP w/ inspection & 10.01~\good{$-6.7$} & 9.35~\bad{$+3.0$} & 15.07~\bad{$+3.3$} \\
\midrule
\multicolumn{4}{@{}l}{\emph{Qwen3.5-9B}} \\
unedited & 9.38~\blank & 7.30~\blank & 12.67~\blank \\
WSP & 9.17~\good{$-2.2$} & 7.35~\bad{$+0.7$} & 12.77~\bad{$+0.7$} \\
MapWSP & 8.44~\good{$-10.0$} & 7.52~\bad{$+3.0$} & 12.99~\bad{$+2.5$} \\
MapWSP w/ inspection & 8.50~\good{$-9.4$} & 7.61~\bad{$+4.2$} & 13.13~\bad{$+3.6$} \\

%% file: tables/steps.tex
Attention output reduced & 9 to 21 & 11 & $-2.79$ to 0.00 & $-0.02$ to $+0.05$ & $-0.06$ to $+0.04$ \\
Attention output reduced & 34 to 88 & 7 & $-4.04$ to $-0.32$ & $+0.39$ to $+2.03$ & $+0.25$ to $+1.83$ \\
Attention output partly restored & 42 to 44 & 2 & $-0.64$ to $-0.27$ & $-1.28$ to $-0.62$ & $-0.98$ to $-0.52$ \\
MLP output reduced & 10 to 36 & 9 & $-0.37$ to $-0.02$ & $-0.03$ to $+0.40$ & $-0.04$ to $+0.42$ \\

%% file: tables/steps_all.tex
4B & MapWSP & 6 to 7 & attention, layer 16 & 0.0 & 10.4 & $-2.79$ & $-0.02$ & $-0.06$ \\
 &  & 7 to 8 & attention, layer 16 & 10.4 & 15.9 & $-0.92$ & $+0.01$ & $-0.01$ \\
 &  & 8 to 9 & attention, layer 16 & 15.9 & 20.7 & $-0.57$ & $+0.01$ & 0.00 \\
 &  & 9 to 10 & attention, layer 10 & 0.0 & 9.1 & $-0.75$ & $-0.02$ & $-0.06$ \\
 &  & 10 to 11 & attention, layer 14 & 0.0 & 8.6 & 0.00 & $+0.01$ & $+0.04$ \\
 &  & 11 to 13 & attention, layer 22 & 0.0 & 8.8 & $-0.04$ & $+0.04$ & $+0.02$ \\
 &  & 13 to 14 & attention, layer 13 & 0.0 & 9.3 & $-0.35$ & $-0.01$ & $-0.01$ \\
 &  & 14 to 16 & attention, layer 5 & 0.0 & 9.2 & $-0.78$ & 0.00 & $-0.01$ \\
 &  & 16 to 17 & attention, layer 5 & 9.2 & 14.3 & $-0.33$ & $+0.04$ & $+0.02$ \\
 &  & 17 to 19 & attention, layer 5 & 14.3 & 16.8 & $-0.14$ & $+0.02$ & $+0.02$ \\
\midrule
4B & MapWSP w/ inspection & 5 to 6 & attention, layer 16 & 0.0 & 18.0 & $-0.95$ & $+0.05$ & $+0.03$ \\
 &  & 11 to 12 & attention, layer 16 & 69.9 & 41.9 & $-0.27$ & $-0.62$ & $-0.52$ \\
 &  & 12 to 13 & MLP, layer 1 & 19.2 & 36.0 & $-0.18$ & $+0.26$ & $+0.42$ \\
 &  & 17 to 18 & MLP, layer 14 & 0.0 & 17.1 & $-0.08$ & $+0.03$ & $-0.01$ \\
 &  & 19 to 20 & MLP, layer 17 & 0.0 & 14.6 & $-0.05$ & $+0.08$ & $+0.09$ \\
\midrule
9B & MapWSP & 8 to 11 & attention, layer 13 & 0.0 & 55.4 & $-3.35$ & $+0.53$ & $+0.39$ \\
 &  & 11 to 12 & attention, layer 14 & 0.0 & 45.1 & $-0.60$ & $+0.60$ & $+0.43$ \\
 &  & 12 to 13 & attention, layer 16 & 0.0 & 44.1 & $-1.24$ & $+0.54$ & $+0.41$ \\
 &  & 13 to 15 & MLP, layer 15 & 0.0 & 22.4 & $-0.31$ & $-0.03$ & $-0.04$ \\
 &  & 15 to 16 & attention, layer 10 & 0.0 & 33.8 & $-0.35$ & $+0.39$ & $+0.25$ \\
 &  & 17 to 18 & MLP, layer 1 & 0.0 & 24.5 & $-0.37$ & $+0.25$ & $+0.18$ \\
 &  & 18 to 20 & MLP, layer 0 & 0.0 & 18.9 & $-0.14$ & $+0.40$ & $+0.14$ \\
\midrule
9B & MapWSP w/ inspection & 4 to 11 & attention, layer 13 & 0.0 & 88.0 & $-4.04$ & $+2.03$ & $+1.83$ \\
 &  & 11 to 12 & attention, layer 16 & 0.0 & 55.5 & $-0.48$ & $+0.85$ & $+0.57$ \\
 &  & 12 to 13 & attention, layer 4 & 0.0 & 55.1 & $-0.32$ & $+0.94$ & $+0.61$ \\
 &  & 16 to 17 & MLP, layer 4 & 0.0 & 21.0 & $-0.02$ & $+0.16$ & $+0.17$ \\
 &  & 17 to 18 & attention, layer 13 & 88.0 & 44.0 & $-0.64$ & $-1.28$ & $-0.98$ \\
 &  & 18 to 19 & MLP, layer 0 & 0.0 & 9.9 & $-0.02$ & $+0.39$ & $+0.08$ \\
 &  & 19 to 20 & MLP, layer 14 & 0.0 & 14.7 & $-0.06$ & $+0.04$ & $+0.01$ \\

%% file: tables/undo.tex
4B & unedited & 60.3 & 68.3 & 30.7 & 0.0 & -- & 0.0 & 0.0 & 0.0 \\
4B MapWSP w/ inspection & full edit & 54.8 & 62.0 & 29.3 & $\mathbf{-4.4}$ (1.0) & -- & $-6.7$ & $+3.0$ & $+3.3$ \\
 & MLPs undone & 58.5 & 61.8 & 26.8 & $\mathbf{-4.1}$ (1.0) & $+0.3$ (1.1) & $-5.5$ & $+2.4$ & $+2.7$ \\
 & MLPs only & 59.3 & 65.8 & 30.3 & $-1.3$ (0.9) & $+3.1$ (1.1) & $-3.4$ & $+0.8$ & $+0.9$ \\
\midrule
9B & unedited & 66.2 & 72.8 & 34.3 & 0.0 & -- & 0.0 & 0.0 & 0.0 \\
9B MapWSP & full edit & 65.3 & 67.3 & 31.5 & $\mathbf{-3.1}$ (1.0) & -- & $-10.0$ & $+3.0$ & $+2.5$ \\
 & MLPs undone & 63.5 & 69.0 & 31.3 & $\mathbf{-3.2}$ (1.0) & $-0.1$ (1.1) & $-8.6$ & $+2.0$ & $+1.9$ \\
9B MapWSP w/ inspection & full edit & 62.5 & 69.3 & 30.0 & $\mathbf{-3.8}$ (1.0) & -- & $-9.4$ & $+4.2$ & $+3.6$ \\
 & MLPs undone & 61.0 & 69.8 & 36.0 & $\mathbf{-2.2}$ (1.0) & $+1.7$ (1.1) & $-7.0$ & $+1.8$ & $+1.8$ \\

%% file: tables/rounds_4b.tex
WSP & 1 & $-0.81$ & $-0.76$ & $-0.82$ & $-0.08$ & $-0.07$ \\
 & 2 & $-1.02$ & $-0.97$ & $-1.07$ & $+0.03$ & $+0.07$ \\
 & 4 & $-1.13$ & $-1.14$ & $-1.24$ & $+0.08$ & $+0.04$ \\
 & 8 & $-1.18$ & $-1.18$ & $-1.25$ & $+0.01$ & 0.00 \\
 & 10 & $-1.21$ & $-1.22$ & $-1.30$ & $+0.03$ & $+0.02$ \\
 & 11 & $-1.79$ & $-1.77$ & $-1.84$ & $-0.06$ & $-0.15$ \\
 & 15 & $-1.82$ & $-1.81$ & $-1.87$ & $+0.01$ & $-0.12$ \\
\midrule
MapWSP & 1 & $-1.23$ & $-1.13$ & $-1.19$ & $+0.01$ & $-0.04$ \\
 & 3 & $-1.71$ & $-1.60$ & $-1.67$ & $+0.44$ & $+0.53$ \\
 & 4 & $-1.72$ & $-1.59$ & $-1.67$ & $+0.44$ & $+0.52$ \\
 & 5 & $-1.98$ & $-1.83$ & $-1.91$ & $+0.39$ & $+0.43$ \\
 & 6 & $-1.98$ & $-1.83$ & $-1.91$ & $+0.39$ & $+0.43$ \\
 & 7 & $-5.00$ & $-4.45$ & $-4.70$ & $+0.36$ & $+0.37$ \\
 & 8 & $-6.01$ & $-5.33$ & $-5.62$ & $+0.37$ & $+0.36$ \\
 & 9 & $-6.67$ & $-5.87$ & $-6.19$ & $+0.39$ & $+0.37$ \\
 & 10 & $-7.54$ & $-6.59$ & $-6.95$ & $+0.37$ & $+0.31$ \\
 & 11 & $-7.55$ & $-6.61$ & $-6.95$ & $+0.38$ & $+0.34$ \\
 & 13 & $-7.55$ & $-6.65$ & $-6.99$ & $+0.42$ & $+0.36$ \\
 & 14 & $-7.94$ & $-6.97$ & $-7.34$ & $+0.42$ & $+0.36$ \\
 & 16 & $-8.83$ & $-7.70$ & $-8.12$ & $+0.42$ & $+0.34$ \\
 & 17 & $-9.23$ & $-8.00$ & $-8.45$ & $+0.46$ & $+0.37$ \\
 & 19 & $-9.38$ & $-8.14$ & $-8.59$ & $+0.48$ & $+0.39$ \\
 & 20 & $-9.41$ & $-8.16$ & $-8.61$ & $+0.47$ & $+0.43$ \\
\midrule
MapWSP w/ inspection & 1 & $-1.67$ & $-1.74$ & $-1.81$ & $+1.01$ & $+1.18$ \\
 & 2 & $-1.78$ & $-1.84$ & $-1.91$ & $+1.57$ & $+1.90$ \\
 & 3 & $-2.09$ & $-2.18$ & $-2.22$ & $+1.61$ & $+2.01$ \\
 & 4 & $-2.11$ & $-2.16$ & $-2.22$ & $+1.72$ & $+2.17$ \\
 & 5 & $-2.32$ & $-2.37$ & $-2.43$ & $+1.67$ & $+2.10$ \\
 & 6 & $-3.32$ & $-3.22$ & $-3.37$ & $+1.72$ & $+2.13$ \\
 & 8 & $-5.89$ & $-5.31$ & $-5.58$ & $+3.22$ & $+3.24$ \\
 & 9 & $-5.95$ & $-5.35$ & $-5.62$ & $+3.25$ & $+3.28$ \\
 & 11 & $-6.27$ & $-5.76$ & $-5.95$ & $+3.29$ & $+3.41$ \\
 & 12 & $-6.50$ & $-6.04$ & $-6.22$ & $+2.67$ & $+2.89$ \\
 & 13 & $-6.59$ & $-6.25$ & $-6.40$ & $+2.94$ & $+3.32$ \\
 & 14 & $-6.61$ & $-6.27$ & $-6.42$ & $+2.89$ & $+3.24$ \\
 & 16 & $-6.66$ & $-6.31$ & $-6.47$ & $+2.89$ & $+3.25$ \\
 & 17 & $-6.70$ & $-6.34$ & $-6.51$ & $+2.89$ & $+3.25$ \\
 & 18 & $-6.76$ & $-6.43$ & $-6.59$ & $+2.92$ & $+3.24$ \\
 & 19 & $-6.79$ & $-6.46$ & $-6.61$ & $+2.92$ & $+3.24$ \\
 & 20 & $-6.86$ & $-6.53$ & $-6.66$ & $+2.99$ & $+3.32$ \\

%% file: tables/rounds_9b.tex
WSP & 1 & $-0.37$ & $-0.35$ & $-0.37$ & $-0.05$ & $-0.05$ \\
 & 2 & $-0.41$ & $-0.39$ & $-0.42$ & $-0.04$ & $-0.02$ \\
 & 3 & $-0.56$ & $-0.53$ & $-0.56$ & $-0.03$ & 0.00 \\
 & 4 & $-0.56$ & $-0.53$ & $-0.56$ & $-0.03$ & 0.00 \\
 & 5 & $-1.35$ & $-1.30$ & $-1.34$ & $+0.03$ & $+0.02$ \\
 & 6 & $-1.45$ & $-1.41$ & $-1.45$ & $+0.21$ & $+0.25$ \\
 & 9 & $-1.57$ & $-1.54$ & $-1.58$ & $+0.23$ & $+0.30$ \\
 & 11 & $-1.76$ & $-1.73$ & $-1.79$ & $+0.32$ & $+0.40$ \\
 & 12 & $-1.97$ & $-1.95$ & $-2.01$ & $+0.47$ & $+0.55$ \\
 & 13 & $-2.15$ & $-2.13$ & $-2.20$ & $+0.66$ & $+0.74$ \\
 & 17 & $-2.15$ & $-2.13$ & $-2.20$ & $+0.66$ & $+0.74$ \\
 & 19 & $-2.18$ & $-2.16$ & $-2.23$ & $+0.66$ & $+0.74$ \\
\midrule
MapWSP & 1 & $-0.93$ & $-0.89$ & $-0.93$ & $-0.02$ & $+0.01$ \\
 & 2 & $-1.93$ & $-1.87$ & $-1.95$ & $+0.01$ & $+0.08$ \\
 & 3 & $-2.09$ & $-2.00$ & $-2.09$ & $+0.01$ & $+0.09$ \\
 & 6 & $-2.68$ & $-2.59$ & $-2.70$ & $+0.70$ & $+1.03$ \\
 & 7 & $-2.76$ & $-2.67$ & $-2.76$ & $+0.73$ & $+1.10$ \\
 & 8 & $-2.82$ & $-2.76$ & $-2.86$ & $+0.72$ & $+1.00$ \\
 & 11 & $-6.19$ & $-5.74$ & $-6.22$ & $+1.25$ & $+1.39$ \\
 & 12 & $-6.78$ & $-6.20$ & $-6.82$ & $+1.85$ & $+1.82$ \\
 & 13 & $-7.90$ & $-7.30$ & $-8.06$ & $+2.38$ & $+2.23$ \\
 & 15 & $-8.20$ & $-7.57$ & $-8.37$ & $+2.35$ & $+2.19$ \\
 & 16 & $-8.53$ & $-7.95$ & $-8.72$ & $+2.74$ & $+2.44$ \\
 & 17 & $-9.06$ & $-8.88$ & $-9.47$ & $+2.34$ & $+2.20$ \\
 & 18 & $-9.43$ & $-9.28$ & $-9.84$ & $+2.60$ & $+2.38$ \\
 & 20 & $-9.59$ & $-9.42$ & $-9.99$ & $+2.99$ & $+2.51$ \\
\midrule
MapWSP w/ inspection & 1 & $-2.30$ & $-2.24$ & $-2.32$ & $-0.02$ & $+0.22$ \\
 & 2 & $-2.36$ & $-2.29$ & $-2.36$ & $-0.03$ & $+0.20$ \\
 & 3 & $-2.44$ & $-2.42$ & $-2.53$ & $+0.02$ & $+0.27$ \\
 & 4 & $-2.49$ & $-2.50$ & $-2.61$ & $+0.02$ & $+0.28$ \\
 & 11 & $-6.54$ & $-6.07$ & $-6.65$ & $+2.05$ & $+2.11$ \\
 & 12 & $-6.92$ & $-6.41$ & $-7.12$ & $+2.90$ & $+2.68$ \\
 & 13 & $-6.95$ & $-6.64$ & $-7.44$ & $+3.84$ & $+3.29$ \\
 & 14 & $-7.45$ & $-7.23$ & $-7.96$ & $+3.80$ & $+3.23$ \\
 & 15 & $-8.04$ & $-7.97$ & $-8.61$ & $+3.68$ & $+3.28$ \\
 & 16 & $-8.05$ & $-8.13$ & $-8.66$ & $+4.91$ & $+4.29$ \\
 & 17 & $-8.10$ & $-8.06$ & $-8.68$ & $+5.08$ & $+4.46$ \\
 & 18 & $-8.70$ & $-8.76$ & $-9.32$ & $+3.80$ & $+3.48$ \\
 & 19 & $-8.72$ & $-8.78$ & $-9.34$ & $+4.18$ & $+3.56$ \\
 & 20 & $-8.78$ & $-8.82$ & $-9.39$ & $+4.23$ & $+3.57$ \\

%% file: refs.bib
@article{takehi2026sparks,
  title={Sparks of Weight-Space Programming: LLMs can natively read \& write neural network weights},
  author={Takehi, Rikiya and Teoh, Jayden and Zhang, Alex and Khattab, Omar},
  journal={Blog post},
  volume={2},
  year={2026}
}

@misc{hu2026exploring,
      title={Exploring Weight-Space Programming: Capabilities, Generalization, and Limitations}, 
      author={Junru Hu and Cheng Tang and Wei Li and Hongze Zhu and Chun-Mei Feng and Qi Zhang and Yirong Chen and Ming Hu},
      year={2026},
      eprint={2611.09382},
      archivePrefix={arXiv},
      primaryClass={cs.AI},
      url={https://arxiv.org/abs/2611.09382}, 
}

@article{srivastava2026extinguishing,
  title={Extinguishing the Sparks of Weight-Space Programming: What Frontier LLMs Actually Do When They Read and Edit Neural Network Weights},
  author={Srivastava, Laven and Nandwani, Harsh},
  journal={arXiv preprint arXiv:2612.07194},
  year={2026}
}

@misc{hennara2026edits,
      title={Edits Without Abilities: Weight-Space Programming on a Small Vision-Language Model}, 
      author={Khalil Hennara and Muhammad Hreden and Sara Chrouf and Safwan AlModhayan},
      year={2026},
      eprint={2611.39858},
      archivePrefix={arXiv},
      primaryClass={cs.AI},
      url={https://arxiv.org/abs/2611.39858}, 
}

@misc{skianis2026icl,
      title={Weight-Space Programming Writes In-Context Learning and Matches Fine-Tuning in Language Models}, 
      author={Konstantinos Skianis and Aristidis Likas},
      year={2026},
      eprint={2611.26841},
      archivePrefix={arXiv},
      primaryClass={cs.CL},
      url={https://arxiv.org/abs/2611.26841}, 
}

@article{schmeisser2026diagnosis,
  title={From Diagnosis to Repair: An Empirical Study of Weight-Space Programming},
  author={Schmeisser, Fabian and Riaz, Nauman and Naseem, Khola and Khalid, Nabeel and Dengel, Andreas and Ahmed, Sheraz},
  journal={arXiv preprint arXiv:2612.14947},
  year={2026}
}

@misc{marasini2026weightbench,
      title={WeightBench: Evaluating Language Models as Weight-Space Programmers}, 
      author={Aayush Marasini and Barsat Khadka and Nick Rahimi},
      year={2026},
      eprint={2611.18553},
      archivePrefix={arXiv},
      primaryClass={cs.LG},
      url={https://arxiv.org/abs/2611.18553}, 
}

@article{moreira2026bench,
  title={How much weight can your LLM bench? Benchmarking weight-space programming on open language models},
  author={Moreira, Pedro and Lumburovska, Leonida},
  journal={arXiv preprint arXiv:2611.36676},
  year={2026}
}

@article{aksoy2026wisa,
  title={W-ISA: Transactional Execution of Weight-Space Intervention Programs},
  author={Aksoy, Ekrem},
  journal={arXiv preprint arXiv:2611.13232},
  year={2026}
}

@misc{pachocki2026perplexity,
  title = {Perplexity and Intelligence},
  author = {Pachocki, Jakub},
  year = {2026},
  month = nov,
  howpublished = {\url{https://openai.com/index/perplexity-and-intelligence/}},
  note = {OpenAI}
}

@inproceedings{gu2024editing,
    title = "Model Editing Harms General Abilities of Large Language Models: Regularization to the Rescue",
    author = "Gu, Jia-Chen  and
      Xu, Hao-Xiang  and
      Ma, Jun-Yu  and
      Lu, Pan  and
      Ling, Zhen-Hua  and
      Chang, Kai-Wei  and
      Peng, Nanyun",
    editor = "Al-Onaizan, Yaser  and
      Bansal, Mohit  and
      Chen, Yun-Nung",
    booktitle = "Proceedings of the 2024 Conference on Empirical Methods in Natural Language Processing",
    month = nov,
    year = "2024",
    address = "Miami, Florida, USA",
    publisher = "Association for Computational Linguistics",
    url = "https://aclanthology.org/2024.emnlp-main.934/",
    doi = "10.18653/v1/2024.emnlp-main.934",
    pages = "16801--16819"
}

@misc{khanal2024compression,
      title={Evaluating the Impact of Compression Techniques on Task-Specific Performance of Large Language Models}, 
      author={Bishwash Khanal and Jeffery M. Capone},
      year={2024},
      eprint={2409.11233},
      archivePrefix={arXiv},
      primaryClass={cs.CL},
      url={https://arxiv.org/abs/2409.11233}, 
}

@misc{ji2024calibration,
      title={Beware of Calibration Data for Pruning Large Language Models}, 
      author={Yixin Ji and Yang Xiang and Juntao Li and Qingrong Xia and Ping Li and Xinyu Duan and Zhefeng Wang and Min Zhang},
      year={2025},
      eprint={2410.17711},
      archivePrefix={arXiv},
      primaryClass={cs.CL},
      url={https://arxiv.org/abs/2410.17711}, 
}

@article{merity2017wikitext,
  title={Pointer sentinel mixture models},
  author={Merity, Stephen and Xiong, Caiming and Bradbury, James and Socher, Richard},
  journal={arXiv preprint arXiv:1609.07843},
  year={2016}
}

@article{raffel2020t5,
author = {Raffel, Colin and Shazeer, Noam and Roberts, Adam and Lee, Katherine and Narang, Sharan and Matena, Michael and Zhou, Yanqi and Li, Wei and Liu, Peter J.},
title = {Exploring the limits of transfer learning with a unified text-to-text transformer},
year = {2020},
issue_date = {January 2020},
publisher = {JMLR.org},
volume = {21},
number = {1},
issn = {1532-4435},
journal = {J. Mach. Learn. Res.},
month = jan,
articleno = {140},
numpages = {67}
}

@inproceedings{rajpurkar2016squad,
    title = "{SQ}u{AD}: 100,000+ Questions for Machine Comprehension of Text",
    author = "Rajpurkar, Pranav  and
      Zhang, Jian  and
      Lopyrev, Konstantin  and
      Liang, Percy",
    editor = "Su, Jian  and
      Duh, Kevin  and
      Carreras, Xavier",
    booktitle = "Proceedings of the 2016 Conference on Empirical Methods in Natural Language Processing",
    month = nov,
    year = "2016",
    address = "Austin, Texas",
    publisher = "Association for Computational Linguistics",
    url = "https://aclanthology.org/D16-1264/",
    doi = "10.18653/v1/D16-1264",
    pages = "2383--2392"
}

@article{hu2022lora,
  title={Lora: Low-rank adaptation of large language models},
  author={Hu, Edward J and Shen, Yelong and Wallis, Phillip and Allen-Zhu, Zeyuan and Li, Yuanzhi and Wang, Shean and Wang, Lu and Chen, Weizhu},
  journal={arXiv preprint arXiv:2106.09685},
  year={2021}
}

@article{hendrycks2021math,
  title={Measuring Mathematical Problem Solving With the MATH Dataset},
  author={Dan Hendrycks and Collin Burns and Saurav Kadavath and Akul Arora and Steven Basart and Eric Tang and Dawn Song and Jacob Steinhardt},
  journal={NeurIPS},
  year={2021}
}

@misc{lightman2023verify,
      title={Let's Verify Step by Step}, 
      author={Hunter Lightman and Vineet Kosaraju and Yura Burda and Harri Edwards and Bowen Baker and Teddy Lee and Jan Leike and John Schulman and Ilya Sutskever and Karl Cobbe},
      year={2023},
      eprint={2305.20050},
      archivePrefix={arXiv},
      primaryClass={cs.LG},
      url={https://arxiv.org/abs/2305.20050}, 
}

@inproceedings{suzgun2023bbh,
    title = "Challenging {BIG}-Bench Tasks and Whether Chain-of-Thought Can Solve Them",
    author = {Suzgun, Mirac  and
      Scales, Nathan  and
      Sch{\"a}rli, Nathanael  and
      Gehrmann, Sebastian  and
      Tay, Yi  and
      Chung, Hyung Won  and
      Chowdhery, Aakanksha  and
      Le, Quoc  and
      Chi, Ed  and
      Zhou, Denny  and
      Wei, Jason},
    editor = "Rogers, Anna  and
      Boyd-Graber, Jordan  and
      Okazaki, Naoaki",
    booktitle = "Findings of the {A}ssociation for {C}omputational {L}inguistics: {ACL} 2023",
    month = jul,
    year = "2023",
    address = "Toronto, Canada",
    publisher = "Association for Computational Linguistics",
    url = "https://aclanthology.org/2023.findings-acl.824/",
    doi = "10.18653/v1/2023.findings-acl.824",
    pages = "13003--13051"
}

@misc{wang2024mmlupro,
      title={MMLU-Pro: A More Robust and Challenging Multi-Task Language Understanding Benchmark}, 
      author={Yubo Wang and Xueguang Ma and Ge Zhang and Yuansheng Ni and Abhranil Chandra and Shiguang Guo and Weiming Ren and Aaran Arulraj and Xuan He and Ziyan Jiang and Tianle Li and Max Ku and Kai Wang and Alex Zhuang and Rongqi Fan and Xiang Yue and Wenhu Chen},
      year={2024},
      eprint={2406.01574},
      archivePrefix={arXiv},
      primaryClass={cs.CL},
      url={https://arxiv.org/abs/2406.01574}, 
}

@inproceedings{kazemi2025bbeh,
    title = "{BIG}-Bench Extra Hard",
    author = "Kazemi, Mehran  and
      Fatemi, Bahare  and
      Bansal, Hritik  and
      Palowitch, John  and
      Anastasiou, Chrysovalantis  and
      Mehta, Sanket Vaibhav  and
      Jain, Lalit K  and
      Aglietti, Virginia  and
      Jindal, Disha  and
      Chen, Peter  and
      Dikkala, Nishanth  and
      Tyen, Gladys  and
      Liu, Xin  and
      Shalit, Uri  and
      Chiappa, Silvia  and
      Olszewska, Kate  and
      Tay, Yi  and
      Tran, Vinh Q.  and
      Le, Quoc V  and
      Firat, Orhan",
    editor = "Che, Wanxiang  and
      Nabende, Joyce  and
      Shutova, Ekaterina  and
      Pilehvar, Mohammad Taher",
    booktitle = "Proceedings of the 63rd Annual Meeting of the {A}ssociation for {C}omputational {L}inguistics (Volume 1: Long Papers)",
    month = jul,
    year = "2025",
    address = "Vienna, Austria",
    publisher = "Association for Computational Linguistics",
    url = "https://aclanthology.org/2025.acl-long.1285/",
    doi = "10.18653/v1/2025.acl-long.1285",
    pages = "26473--26501",
    ISBN = "979-8-89176-251-0"
}

@misc{yu2025dapo,
      title={DAPO: An Open-Source LLM Reinforcement Learning System at Scale}, 
      author={Qiying Yu and Zheng Zhang and Ruofei Zhu and Yufeng Yuan and Xiaochen Zuo and Yu Yue and Weinan Dai and Tiantian Fan and Gaohong Liu and Lingjun Liu and Xin Liu and Haibin Lin and Zhiqi Lin and Bole Ma and Guangming Sheng and Yuxuan Tong and Chi Zhang and Mofan Zhang and Wang Zhang and Hang Zhu and Jinhua Zhu and Jiaze Chen and Jiangjie Chen and Chengyi Wang and Hongli Yu and Yuxuan Song and Xiangpeng Wei and Hao Zhou and Jingjing Liu and Wei-Ying Ma and Ya-Qin Zhang and Lin Yan and Mu Qiao and Yonghui Wu and Mingxuan Wang},
      year={2025},
      eprint={2503.14476},
      archivePrefix={arXiv},
      primaryClass={cs.LG},
      url={https://arxiv.org/abs/2503.14476}, 
}

@misc{sharma2025openevolve,
  title = {{OpenEvolve}: an open-source evolutionary coding agent},
  author = {Sharma, Asankhaya},
  year = {2025},
  howpublished = {\url{https://github.com/codelion/openevolve}}
}

@misc{qwen2026qwen35,
  title = {{Qwen3.5}: Towards Native Multimodal Agents},
  author = {{Qwen Team}},
  year = {2026},
  month = feb,
  howpublished = {\url{https://qwen.ai/blog?id=qwen3.5}}
}

@misc{openai2026gpt62,
  title = {{GPT-6.2} System Card},
  author = {{OpenAI}},
  year = {2026},
  month = nov,
  howpublished = {\url{https://deploymentsafety.openai.com/gpt-6-2-astra-sol}}
}

@inproceedings{yang2025gated,
title={Gated Delta Networks: Improving Mamba2 with Delta Rule},
author={Songlin Yang and Jan Kautz and Ali Hatamizadeh},
booktitle={The Thirteenth International Conference on Learning Representations},
year={2025},
url={https://openreview.net/forum?id=r8H7xhYPwz}
}

@inproceedings{michel2019sixteen,
 author = {Michel, Paul and Levy, Omer and Neubig, Graham},
 booktitle = {Advances in Neural Information Processing Systems},
 editor = {H. Wallach and H. Larochelle and A. Beygelzimer and F. d\textquotesingle Alch\'{e}-Buc and E. Fox and R. Garnett},
 pages = {},
 publisher = {Curran Associates, Inc.},
 title = {Are Sixteen Heads Really Better than One?},
 url = {https://proceedings.neurips.cc/paper_files/paper/2019/file/2c601ad9d2ff9bc8b282670cdd54f69f-Paper.pdf},
 volume = {32},
 year = {2019}
}

@misc{belrose2023tuned,
      title={Eliciting Latent Predictions from Transformers with the Tuned Lens}, 
      author={Nora Belrose and Igor Ostrovsky and Lev McKinney and Zach Furman and Logan Smith and Danny Halawi and Stella Biderman and Jacob Steinhardt},
      year={2025},
      eprint={2303.08112},
      archivePrefix={arXiv},
      primaryClass={cs.LG},
      url={https://arxiv.org/abs/2303.08112}, 
}

@inproceedings{sinitsin2020editable,
title={Editable Neural Networks},
author={Anton Sinitsin and Vsevolod Plokhotnyuk and Dmitry Pyrkin and Sergei Popov and Artem Babenko},
booktitle={International Conference on Learning Representations},
year={2020},
url={https://openreview.net/forum?id=HJedXaEtvS}
}

@inproceedings{decao2021editing,
    title = "Editing Factual Knowledge in Language Models",
    author = "De Cao, Nicola  and
      Aziz, Wilker  and
      Titov, Ivan",
    editor = "Moens, Marie-Francine  and
      Huang, Xuanjing  and
      Specia, Lucia  and
      Yih, Scott Wen-tau",
    booktitle = "Proceedings of the 2021 Conference on Empirical Methods in Natural Language Processing",
    month = nov,
    year = "2021",
    address = "Online and Punta Cana, Dominican Republic",
    publisher = "Association for Computational Linguistics",
    url = "https://aclanthology.org/2021.emnlp-main.522/",
    doi = "10.18653/v1/2021.emnlp-main.522",
    pages = "6491--6506"
}

@misc{mitchell2022mend,
      title={Fast Model Editing at Scale}, 
      author={Eric Mitchell and Charles Lin and Antoine Bosselut and Chelsea Finn and Christopher D. Manning},
      year={2022},
      eprint={2110.11309},
      archivePrefix={arXiv},
      primaryClass={cs.LG},
      url={https://arxiv.org/abs/2110.11309}, 
}

@article{meng2022rome,
  title={Locating and Editing Factual Associations in {GPT}},
  author={Kevin Meng and David Bau and Alex Andonian and Yonatan Belinkov},
  journal={Advances in Neural Information Processing Systems},
  volume={36},
  year={2022},
  note={arXiv:2202.05262}
}

@inproceedings{meng2023memit,
title={Mass-Editing Memory in a Transformer},
author={Kevin Meng and Arnab Sen Sharma and Alex J Andonian and Yonatan Belinkov and David Bau},
booktitle={The Eleventh International Conference on Learning Representations },
year={2023},
url={https://openreview.net/forum?id=MkbcAHIYgyS}
}

@inproceedings{fang2025alphaedit,
title={AlphaEdit: Null-Space Constrained Model Editing for Language Models},
author={Junfeng Fang and Houcheng Jiang and Kun Wang and Yunshan Ma and Jie Shi and Xiang Wang and Xiangnan He and Tat-Seng Chua},
booktitle={The Thirteenth International Conference on Learning Representations},
year={2025},
url={https://openreview.net/forum?id=HvSytvg3Jh}
}

@inproceedings{yao2023editing,
    title = "Editing Large Language Models: Problems, Methods, and Opportunities",
    author = "Yao, Yunzhi  and
      Wang, Peng  and
      Tian, Bozhong  and
      Cheng, Siyuan  and
      Li, Zhoubo  and
      Deng, Shumin  and
      Chen, Huajun  and
      Zhang, Ningyu",
    editor = "Bouamor, Houda  and
      Pino, Juan  and
      Bali, Kalika",
    booktitle = "Proceedings of the 2023 Conference on Empirical Methods in Natural Language Processing",
    month = dec,
    year = "2023",
    address = "Singapore",
    publisher = "Association for Computational Linguistics",
    url = "https://aclanthology.org/2023.emnlp-main.632/",
    doi = "10.18653/v1/2023.emnlp-main.632",
    pages = "10222--10240"
}

@inproceedings{ilharco2023task,
title={Editing models with task arithmetic},
author={Gabriel Ilharco and Marco Tulio Ribeiro and Mitchell Wortsman and Ludwig Schmidt and Hannaneh Hajishirzi and Ali Farhadi},
booktitle={The Eleventh International Conference on Learning Representations },
year={2023},
url={https://openreview.net/forum?id=6t0Kwf8-jrj}
}

@article{romera2024funsearch,
author = {Romera-Paredes, Bernardino and Barekatain, Mohammadamin and Novikov, Alexander and Balog, Matej and Kumar, M. and Dupont, Emilien and Ruiz, Francisco and Ellenberg, Jordan and Wang, Pengming and Fawzi, Omar and Kohli, Pushmeet and Fawzi, Alhussein},
year = {2023},
month = {12},
pages = {},
title = {Mathematical discoveries from program search with large language models},
volume = {625},
journal = {Nature},
doi = {10.1038/s41586-023-06924-6}
}

@article{yang2026steering,
  title={Steering Out of the Loop: Does Weight-Space Programming Add Reasoning Ability?},
  author={Yang, Xinye and Wang, Yuli and Bai, Harrison},
  journal={arXiv preprint arXiv:2611.38097},
  year={2026}
}

@misc{bolik2026knowledge,
      title={Weight-Space Programming as Knowledge Editing: An Exploratory Study of Agent Strategies}, 
      author={Nikolai Bolik and Artur Andrzejak},
      year={2026},
      eprint={2612.36214},
      archivePrefix={arXiv},
      primaryClass={cs.CL},
      url={https://arxiv.org/abs/2612.36214}, 
}

@inproceedings{brown2020gpt3,
 author = {Brown, Tom and Mann, Benjamin and Ryder, Nick and Subbiah, Melanie and Kaplan, Jared D and Dhariwal, Prafulla and Neelakantan, Arvind and Shyam, Pranav and Sastry, Girish and Askell, Amanda and Agarwal, Sandhini and Herbert-Voss, Ariel and Krueger, Gretchen and Henighan, Tom and Child, Rewon and Ramesh, Aditya and Ziegler, Daniel and Wu, Jeffrey and Winter, Clemens and Hesse, Chris and Chen, Mark and Sigler, Eric and Litwin, Mateusz and Gray, Scott and Chess, Benjamin and Clark, Jack and Berner, Christopher and McCandlish, Sam and Radford, Alec and Sutskever, Ilya and Amodei, Dario},
 booktitle = {Advances in Neural Information Processing Systems},
 editor = {H. Larochelle and M. Ranzato and R. Hadsell and M.F. Balcan and H. Lin},
 pages = {1877--1901},
 publisher = {Curran Associates, Inc.},
 title = {Language Models are Few-Shot Learners},
 url = {https://proceedings.neurips.cc/paper_files/paper/2020/file/1457c0d6bfcb4967418bfb8ac142f64a-Paper.pdf},
 volume = {33},
 year = {2020}
}
